\documentclass[letterpaper]{article} 
\usepackage[preprint]{aaai2027}
\usepackage[hyphens]{url}  
\usepackage{graphicx} 
\usepackage{natbib}  
\usepackage{caption} 
\usepackage{amssymb}
\usepackage{amsmath}
\usepackage{mathtools}
\usepackage{array}
\usepackage{multirow}
\usepackage{pifont}
\newcommand{\cnum}[1]{\ding{\numexpr171+#1\relax}}
\newcommand{\cnumb}[1]{\ding{\numexpr181+#1\relax}}
\usepackage{enumitem}
\usepackage{xcolor}
\usepackage{booktabs}

\title{In4Graph: Incremental Global--Temporal 4D Scene Graph Generation \\ for Dynamic Human Environments}
\author{
    Jaewon Bae\textsuperscript{\rm 1},
    Ue-Hwan Kim\textsuperscript{\rm 1}\corresponding
}
\affiliations{
    \textsuperscript{\rm 1}Gwangju Institute of Science and Technology (GIST), South Korea\\
    jaewonbae@gm.gist.ac.kr, uehwan@gist.ac.kr\\
    \small Accepted to AAAI 2027. Extended version with supplementary material.
}

\newcommand{\budgetG}{1024}
\newcommand{\budgetT}{32}
\newcommand{\trainCapG}{512}
\newcommand{\Kpa}{1}
\newcommand{\Kpb}{3}
\newcommand{\KGa}{1000}
\newcommand{\KGb}{2000}
\newcommand{\KTa}{3}
\newcommand{\KTb}{5}
\newcommand{\gtPerScanG}{547}
\newcommand{\gtPerScanT}{2.99}
\newcommand{\relPerSeqG}{509}
\newcommand{\evPerSeq}{2.8}
\newcommand{\ceilTa}{71.1}
\newcommand{\ceilTb}{88.5}
\newcommand{\ceilGa}{97.7}
\newcommand{\rRec}{0.5}
\newcommand{\numSeq}{1{,}305}
\newcommand{\numScenes}{47}
\newcommand{\seqLenMean}{319}
\newcommand{\numFrames}{416K}
\newcommand{\numClasses}{145}
\newcommand{\numGlobalPred}{six}
\newcommand{\numTemporalPred}{eleven}
\newcommand{\numScenesTrain}{31} \newcommand{\numScenesVal}{7} \newcommand{\numScenesTest}{9} \newcommand{\numSeqTrain}{856} \newcommand{\numSeqVal}{199} \newcommand{\numSeqTest}{250}
\newcommand{\bothRelationBoth}{1{,}617}
\newcommand{\bothRelationTotal}{3{,}692}
\newcommand{\bothRelationPct}{43.8}
\newcommand{\occUnitsA}{368}
\newcommand{\occUnitsB}{245}
\newcommand{\occUnitsC}{134}
\newcommand{\occFallbackUnits}{17}
\newcommand{\numInterScans}{122}
\newcommand{\sgfnGP}{96.2} \newcommand{\sgfnGpaR}{87.0} \newcommand{\sgfnGpaMR}{66.9} \newcommand{\sgfnGpbR}{91.6} \newcommand{\sgfnGpbMR}{79.4}
\newcommand{\sgfnGsAR}{86.7} \newcommand{\sgfnGsAMR}{68.8} \newcommand{\sgfnGsBR}{87.3} \newcommand{\sgfnGsBMR}{77.2}
\newcommand{\sgfnTP}{53.6} \newcommand{\sgfnTpaR}{2.1} \newcommand{\sgfnTpaMR}{1.4} \newcommand{\sgfnTpbR}{2.1} \newcommand{\sgfnTpbMR}{1.4}
\newcommand{\sgfnTsAR}{2.1} \newcommand{\sgfnTsAMR}{1.4} \newcommand{\sgfnTsBR}{2.1} \newcommand{\sgfnTsBMR}{1.4}
\newcommand{\monoGP}{95.2} \newcommand{\monoGpaR}{86.2} \newcommand{\monoGpaMR}{62.6} \newcommand{\monoGpbR}{90.1} \newcommand{\monoGpbMR}{76.4}
\newcommand{\monoGsAR}{86.0} \newcommand{\monoGsAMR}{70.7} \newcommand{\monoGsBR}{87.3} \newcommand{\monoGsBMR}{75.5}
\newcommand{\monoTP}{53.6} \newcommand{\monoTpaR}{2.0} \newcommand{\monoTpaMR}{1.2} \newcommand{\monoTpbR}{2.1} \newcommand{\monoTpbMR}{1.3}
\newcommand{\monoTsAR}{1.9} \newcommand{\monoTsAMR}{1.1} \newcommand{\monoTsBR}{2.0} \newcommand{\monoTsBMR}{1.2}
\newcommand{\psgGP}{81.0} \newcommand{\psgGpaR}{54.9} \newcommand{\psgGpaMR}{55.0} \newcommand{\psgGpbR}{65.8} \newcommand{\psgGpbMR}{67.6}
\newcommand{\psgGsAR}{54.1} \newcommand{\psgGsAMR}{60.4} \newcommand{\psgGsBR}{55.8} \newcommand{\psgGsBMR}{61.5}
\newcommand{\psgTP}{48.4} \newcommand{\psgTpaR}{13.1} \newcommand{\psgTpaMR}{13.6} \newcommand{\psgTpbR}{16.7} \newcommand{\psgTpbMR}{15.2}
\newcommand{\psgTsAR}{10.8} \newcommand{\psgTsAMR}{11.6} \newcommand{\psgTsBR}{12.2} \newcommand{\psgTsBMR}{12.9}
\newcommand{\maclGP}{87.7} \newcommand{\maclGpaR}{62.6} \newcommand{\maclGpaMR}{57.1} \newcommand{\maclGpbR}{74.3} \newcommand{\maclGpbMR}{70.6}
\newcommand{\maclGsAR}{61.7} \newcommand{\maclGsAMR}{64.1} \newcommand{\maclGsBR}{63.7} \newcommand{\maclGsBMR}{64.9}
\newcommand{\maclTP}{2.5} \newcommand{\maclTpaR}{0.5} \newcommand{\maclTpaMR}{0.5} \newcommand{\maclTpbR}{1.5} \newcommand{\maclTpbMR}{1.0}
\newcommand{\maclTsAR}{0.5} \newcommand{\maclTsAMR}{0.5} \newcommand{\maclTsBR}{0.5} \newcommand{\maclTsBMR}{0.5}
\newcommand{\maclGlobalOnly}{98.0}
\newcommand{\maclActTsAR}{35.7} \newcommand{\psgActTsAR}{19.0}
\newcommand{\oursGP}{98.4} \newcommand{\oursGpaR}{92.3} \newcommand{\oursGpaMR}{81.8} \newcommand{\oursGpbR}{95.6} \newcommand{\oursGpbMR}{97.1}
\newcommand{\oursGsAR}{92.3} \newcommand{\oursGsAMR}{95.6} \newcommand{\oursGsBR}{93.0} \newcommand{\oursGsBMR}{95.7}
\newcommand{\oursTP}{99.3} \newcommand{\oursTpaR}{80.1} \newcommand{\oursTpaMR}{81.5} \newcommand{\oursTpbR}{81.3} \newcommand{\oursTpbMR}{82.8}
\newcommand{\oursTsAR}{61.2} \newcommand{\oursTsAMR}{60.4} \newcommand{\oursTsBR}{73.6} \newcommand{\oursTsBMR}{74.7}
\newcommand{\gainGlobalR}{5.6}
\newcommand{\gainTemporalR}{50.3}
\newcommand{\sgfnReadGsAMR}{84.0}
\newcommand{\monoReadGsAMR}{82.4} \newcommand{\monoReadTsAR}{3.6}
\newcommand{\oursMeanTIoU}{81.6}
\newcommand{\psgMeanTIoU}{49.5}
\newcommand{\oursMatchCov}{90.8}
\newcommand{\psgMatchCov}{24.9}
\newcommand{\oursMAPa}{81.2} \newcommand{\oursMAPb}{76.5} \newcommand{\oursMAPc}{60.0}
\newcommand{\psgMAPa}{10.1}  \newcommand{\psgMAPb}{6.4}   \newcommand{\psgMAPc}{2.5}
\newcommand{\bootB}{1{,}000}

\newcommand{\sgfnOccAR}{3.8} \newcommand{\sgfnOccAMR}{1.6} \newcommand{\sgfnOccBR}{0.8} \newcommand{\sgfnOccBMR}{0.8} \newcommand{\sgfnOccCR}{0.0} \newcommand{\sgfnOccCMR}{0.0}
\newcommand{\monoOccAR}{3.3} \newcommand{\monoOccAMR}{1.6} \newcommand{\monoOccBR}{0.8} \newcommand{\monoOccBMR}{0.2} \newcommand{\monoOccCR}{0.0} \newcommand{\monoOccCMR}{0.0}
\newcommand{\psgOccAR}{10.9} \newcommand{\psgOccAMR}{10.5} \newcommand{\psgOccBR}{13.1} \newcommand{\psgOccBMR}{14.8} \newcommand{\psgOccCR}{6.7} \newcommand{\psgOccCMR}{7.7}
\newcommand{\maclOccAR}{0.3} \newcommand{\maclOccAMR}{0.5} \newcommand{\maclOccBR}{0.8} \newcommand{\maclOccBMR}{0.2} \newcommand{\maclOccCR}{0.7} \newcommand{\maclOccCMR}{0.2}
\newcommand{\oursOccAR}{69.6} \newcommand{\oursOccAMR}{60.0} \newcommand{\oursOccBR}{56.7} \newcommand{\oursOccBMR}{58.6} \newcommand{\oursOccCR}{46.3} \newcommand{\oursOccCMR}{54.7}
\newcommand{\sgfnOccATP}{50.3} \newcommand{\sgfnOccBTP}{62.0} \newcommand{\sgfnOccCTP}{75.4}
\newcommand{\monoOccATP}{50.3} \newcommand{\monoOccBTP}{62.0} \newcommand{\monoOccCTP}{75.4}
\newcommand{\psgOccATP}{40.2}  \newcommand{\psgOccBTP}{66.9}  \newcommand{\psgOccCTP}{66.4}
\newcommand{\maclOccATP}{2.2}  \newcommand{\maclOccBTP}{1.6}  \newcommand{\maclOccCTP}{1.5}
\newcommand{\oursOccATP}{98.9} \newcommand{\oursOccBTP}{99.6} \newcommand{\oursOccCTP}{100.0}
\newcommand{\oursOccTPmin}{98.9}
\newcommand{\sgfnOccAPaR}{3.8}  \newcommand{\sgfnOccAPaMR}{1.6}  \newcommand{\sgfnOccBPaR}{0.8}  \newcommand{\sgfnOccBPaMR}{0.8}  \newcommand{\sgfnOccCPaR}{0.0} \newcommand{\sgfnOccCPaMR}{0.0}
\newcommand{\monoOccAPaR}{3.5}  \newcommand{\monoOccAPaMR}{1.9}  \newcommand{\monoOccBPaR}{0.8}  \newcommand{\monoOccBPaMR}{0.2}  \newcommand{\monoOccCPaR}{0.0} \newcommand{\monoOccCPaMR}{0.0}
\newcommand{\psgOccAPaR}{11.7}  \newcommand{\psgOccAPaMR}{11.4}  \newcommand{\psgOccBPaR}{18.0}  \newcommand{\psgOccBPaMR}{19.3}  \newcommand{\psgOccCPaR}{8.2} \newcommand{\psgOccCPaMR}{12.5}
\newcommand{\maclOccAPaR}{0.3}  \newcommand{\maclOccAPaMR}{0.5}  \newcommand{\maclOccBPaR}{0.8}  \newcommand{\maclOccBPaMR}{0.2}  \newcommand{\maclOccCPaR}{0.7} \newcommand{\maclOccCPaMR}{0.2}
\newcommand{\oursOccAPaR}{86.4}  \newcommand{\oursOccAPaMR}{79.6}  \newcommand{\oursOccBPaR}{77.1}  \newcommand{\oursOccBPaMR}{81.5}  \newcommand{\oursOccCPaR}{67.9} \newcommand{\oursOccCPaMR}{85.7}
\newcommand{\intOursEarlyR}{87.6} \newcommand{\intOursEarlyMR}{86.9}
\newcommand{\intOursMidR}{88.5}   \newcommand{\intOursMidMR}{88.8}
\newcommand{\intOursLateR}{88.7}  \newcommand{\intOursLateMR}{91.1}
\newcommand{\intSgfnEarlyR}{82.3} \newcommand{\intSgfnEarlyMR}{80.1}
\newcommand{\intSgfnMidR}{83.2}   \newcommand{\intSgfnMidMR}{78.0}
\newcommand{\intSgfnLateR}{83.2}  \newcommand{\intSgfnLateMR}{81.2}
\newcommand{\intMonoEarlyR}{83.7} \newcommand{\intMonoEarlyMR}{72.9}
\newcommand{\intMonoMidR}{85.7}   \newcommand{\intMonoMidMR}{77.8}
\newcommand{\intMonoLateR}{86.2}  \newcommand{\intMonoLateMR}{87.3}
\newcommand{\oracleGsAR}{91.2}
\newcommand{\oracleTsAR}{61.8}
\newcommand{\fullsceneGsAR}{84.6}
\newcommand{\fullsceneTsAR}{54.4}
\newcommand{\ablNoneNoSkelGR}{92.5} \newcommand{\ablNoneNoSkelGMR}{94.4} \newcommand{\ablNoneNoSkelTR}{53.1} \newcommand{\ablNoneNoSkelTMR}{50.1}
\newcommand{\ablNoneGR}{92.0}   \newcommand{\ablNoneGMR}{93.4}   \newcommand{\ablNoneTR}{59.0}   \newcommand{\ablNoneTMR}{57.5}
\newcommand{\ablGtoTGR}{88.7}   \newcommand{\ablGtoTGMR}{88.3}   \newcommand{\ablGtoTTR}{56.9}   \newcommand{\ablGtoTTMR}{55.5}
\newcommand{\ablTtoGGR}{91.1}   \newcommand{\ablTtoGGMR}{94.4}   \newcommand{\ablTtoGTR}{60.1}   \newcommand{\ablTtoGTMR}{60.1}
\newcommand{\ablSharedNoSkelGR}{87.4} \newcommand{\ablSharedNoSkelGMR}{89.6} \newcommand{\ablSharedNoSkelTR}{52.1} \newcommand{\ablSharedNoSkelTMR}{44.4}
\newcommand{\ablSharedGR}{88.8} \newcommand{\ablSharedGMR}{90.8} \newcommand{\ablSharedTR}{56.6} \newcommand{\ablSharedTMR}{52.1}
\newcommand{\ablNoSkelGR}{91.4} \newcommand{\ablNoSkelGMR}{95.7} \newcommand{\ablNoSkelTR}{54.4} \newcommand{\ablNoSkelTMR}{50.6}
\newcommand{\ablBothGR}{92.3}   \newcommand{\ablBothGMR}{95.6}   \newcommand{\ablBothTR}{61.2}   \newcommand{\ablBothTMR}{60.4}
\newcommand{\gainSkelTR}{6.8}
\newcommand{\gainSkelTMR}{9.8}
\newcommand{\gainExchGMR}{2.2}

\newcommand{\gainFullTR}{8.0}    
\newcommand{\gainFullTMR}{10.3}

\newcommand{\scansOverKTa}{88}
\newcommand{\scansOverKTb}{22}
\newcommand{\scansOverKGa}{28}
\newcommand{\scansOverNG}{28}
\newcommand{\ceilGP}{98.2}
\newcommand{\numKfTest}{72{,}793}
\newcommand{\numFramesTest}{78{,}137}
\newcommand{\kfPct}{93.2}
\newcommand{\actorStaticPct}{9.9}
\newcommand{\sgfnReadGsAR}{86.9}
\newcommand{\sgfnReadTsAR}{2.7}
\newcommand{\sgfnReadTsAMR}{4.6}
\newcommand{\monoReadGsAR}{86.2}
\newcommand{\monoReadTsAMR}{5.2}
\newcommand{\seqLenMedian}{304}
\newcommand{\numObjPerSeq}{198.8}
\newcommand{\eventsPerSeq}{2.83}
\newcommand{\occUnitsAll}{747}
\newcommand{\occFallbackAllKf}{15}
\newcommand{\gdClosebyAll}{531{,}692}
\newcommand{\gdClosebyTr}{342{,}656}
\newcommand{\gdClosebyVa}{78{,}372}
\newcommand{\gdClosebyTe}{110{,}664}
\newcommand{\gdHoldsLhAll}{257}
\newcommand{\gdHoldsLhTr}{170}
\newcommand{\gdHoldsLhVa}{38}
\newcommand{\gdHoldsLhTe}{49}
\newcommand{\gdHoldsRhAll}{286}
\newcommand{\gdHoldsRhTr}{185}
\newcommand{\gdHoldsRhVa}{45}
\newcommand{\gdHoldsRhTe}{56}
\newcommand{\gdInsideAll}{48{,}324}
\newcommand{\gdInsideTr}{31{,}055}
\newcommand{\gdInsideVa}{7{,}052}
\newcommand{\gdInsideTe}{10{,}217}
\newcommand{\gdOnAll}{82{,}906}
\newcommand{\gdOnTr}{54{,}411}
\newcommand{\gdOnVa}{12{,}716}
\newcommand{\gdOnTe}{15{,}779}
\newcommand{\gdSittingAll}{220}
\newcommand{\gdSittingTr}{143}
\newcommand{\gdSittingVa}{33}
\newcommand{\gdSittingTe}{44}
\newcommand{\gdTotalAll}{663{,}685}
\newcommand{\gdTotalTr}{428{,}620}
\newcommand{\gdTotalVa}{98{,}256}
\newcommand{\gdTotalTe}{136{,}809}
\newcommand{\tdCloseAll}{193}
\newcommand{\tdCloseTr}{121}
\newcommand{\tdCloseVa}{31}
\newcommand{\tdCloseTe}{41}
\newcommand{\tdDrinkAll}{74}
\newcommand{\tdDrinkTr}{48}
\newcommand{\tdDrinkVa}{11}
\newcommand{\tdDrinkTe}{15}
\newcommand{\tdGrabAll}{1{,}016}
\newcommand{\tdGrabTr}{651}
\newcommand{\tdGrabVa}{153}
\newcommand{\tdGrabTe}{212}
\newcommand{\tdOpenAll}{250}
\newcommand{\tdOpenTr}{156}
\newcommand{\tdOpenVa}{39}
\newcommand{\tdOpenTe}{55}
\newcommand{\tdPutAll}{130}
\newcommand{\tdPutTr}{87}
\newcommand{\tdPutVa}{18}
\newcommand{\tdPutTe}{25}
\newcommand{\tdPutinAll}{343}
\newcommand{\tdPutinTr}{209}
\newcommand{\tdPutinVa}{52}
\newcommand{\tdPutinTe}{82}
\newcommand{\tdReadAll}{161}
\newcommand{\tdReadTr}{99}
\newcommand{\tdReadVa}{27}
\newcommand{\tdReadTe}{35}
\newcommand{\tdSitAll}{483}
\newcommand{\tdSitTr}{315}
\newcommand{\tdSitVa}{72}
\newcommand{\tdSitTe}{96}
\newcommand{\tdStandupAll}{263}
\newcommand{\tdStandupTr}{172}
\newcommand{\tdStandupVa}{39}
\newcommand{\tdStandupTe}{52}
\newcommand{\tdSwitchoffAll}{90}
\newcommand{\tdSwitchoffTr}{58}
\newcommand{\tdSwitchoffVa}{14}
\newcommand{\tdSwitchoffTe}{18}
\newcommand{\tdSwitchonAll}{689}
\newcommand{\tdSwitchonTr}{452}
\newcommand{\tdSwitchonVa}{97}
\newcommand{\tdSwitchonTe}{140}
\newcommand{\tdTotalAll}{3{,}692}
\newcommand{\tdTotalTr}{2{,}368}
\newcommand{\tdTotalVa}{553}
\newcommand{\tdTotalTe}{771}
\newcommand{\natSgfnPaR}{91.8}
\newcommand{\natSgfnPaMR}{78.1}
\newcommand{\natSgfnPbR}{97.1}
\newcommand{\natSgfnPbMR}{93.6}
\newcommand{\natMonoPaR}{92.8}
\newcommand{\natMonoPaMR}{73.8}
\newcommand{\natMonoPbR}{97.8}
\newcommand{\natMonoPbMR}{93.9}
\newcommand{\maclDiagPairs}{477}
\newcommand{\maclOrigKept}{11}
\newcommand{\maclActorKept}{466}
\newcommand{\psgOrigKept}{233}
\newcommand{\psgActorKept}{472}
\newcommand{\oursKept}{474}
\newcommand{\maclActTP}{98.0}
\newcommand{\maclActTpaR}{48.9}
\newcommand{\maclActTpaMR}{42.6}
\newcommand{\maclActTpbR}{57.8}
\newcommand{\maclActTpbMR}{49.2}
\newcommand{\maclActTsAMR}{28.7}
\newcommand{\maclActTsBR}{45.1}
\newcommand{\maclActTsBMR}{39.8}
\newcommand{\psgActTP}{98.9}
\newcommand{\psgActTpaR}{29.7}
\newcommand{\psgActTpaMR}{26.2}
\newcommand{\psgActTpbR}{34.3}
\newcommand{\psgActTpbMR}{29.2}
\newcommand{\psgActTsAMR}{14.5}
\newcommand{\psgActTsBR}{26.0}
\newcommand{\psgActTsBMR}{23.3}
\newcommand{\occSitSwitchonA}{170}
\newcommand{\occGrabB}{118}
\newcommand{\occGrabPutinC}{86}
\newcommand{\psgTPswitchon}{15.0}
\newcommand{\psgTPsit}{42.7}
\newcommand{\psgTPgrab}{83.2}
\newcommand{\psgTPputin}{73.4}
\newcommand{\psgTPexpA}{43.6}
\newcommand{\psgTPexpB}{62.7}
\newcommand{\psgTPexpC}{64.8}
\newcommand{\psgGrabTPA}{89.5}
\newcommand{\psgGrabTPB}{83.1}
\newcommand{\psgGrabTPC}{78.0}
\newcommand{\errPairN}{3{,}881}
\newcommand{\errPairPct}{36.6}
\newcommand{\errPairG}{3{,}876}
\newcommand{\errPairT}{5}
\newcommand{\errObjN}{5{,}776}
\newcommand{\errObjPct}{54.5}
\newcommand{\errObjG}{5{,}742}
\newcommand{\errObjT}{34}
\newcommand{\errReadN}{847}
\newcommand{\errReadPct}{8.0}
\newcommand{\errReadG}{832}
\newcommand{\errReadT}{15}
\newcommand{\errSpanN}{95}
\newcommand{\errSpanPct}{0.9}
\newcommand{\errSpanG}{0}
\newcommand{\errSpanT}{95}
\newcommand{\errGTAll}{137{,}556}
\newcommand{\errGTG}{136{,}809}
\newcommand{\errGTT}{747}
\newcommand{\errAll}{10{,}599}
\newcommand{\errRate}{7.7}
\newcommand{\errAllT}{149}
\newcommand{\errObjNodes}{1{,}144}
\newcommand{\errObjModeA}{paper$\rightarrow$notes}
\newcommand{\errObjModeAN}{156}
\newcommand{\errObjModeB}{closetdrawer$\rightarrow$powersocket}
\newcommand{\errObjModeBN}{130}
\newcommand{\errReadModeAN}{392}
\newcommand{\errReadModeBN}{162}
\newcommand{\errTempPutN}{3}
\newcommand{\effBatch}{16}
\newcommand{\esPatience}{40}
\newcommand{\skelRF}{80}
\newcommand{\edgeDropRate}{0.5}
\newcommand{\tNodesMean}{12.4}
\newcommand{\tNodesOverPct}{0.24}
\newcommand{\dynActOn}{0.3}
\newcommand{\dynActAlpha}{1.0}
\newcommand{\dynObjThr}{0.5}
\newcommand{\dynAdjGap}{2.5}
\newcommand{\dynActP}{95.9}
\newcommand{\dynActR}{97.2}
\newcommand{\dynActF}{96.5}
\newcommand{\dynObjP}{93.0}
\newcommand{\dynObjR}{91.8}
\newcommand{\dynObjF}{92.4}

\begin{document}

\maketitle

\begin{abstract}
Scene graphs provide embodied agents with a structured representation for maintaining knowledge of their surroundings. In dynamic human environments, this requires both a persistent estimate of the current scene state and recognition of human--object interactions as they occur. Existing 3D scene graph methods typically emphasize persistent scene structure, while many 4D approaches focus on time-varying interactions; jointly modeling both remains underexplored. We formulate incremental global--temporal 4D scene graph generation, in which a system updates a persistent global scene graph while predicting frame-wise temporal human--object relations from streaming 3D observations. We introduce \textbf{In4Graph}, a dual-branch framework that models global and temporal relations in separate predicate spaces and exchanges information bidirectionally between the branches. Persistent scene context supports temporal reasoning, and temporally refined object features update global node representations. We also introduce \textsc{Virtual4DSG}, a benchmark with 3D observations, persistent object identities, human motion, and paired global and temporal relation annotations. On \textsc{Virtual4DSG}, In4Graph achieves global scan-level R@\KGa\ of \oursGsAR\% and temporal scan-level R@\KTa\ of \oursTsAR\%, exceeding the strongest adapted baseline in the main comparison by \gainGlobalR\ and \gainTemporalR\ points, respectively. It also achieves the highest temporal recall at every level of target occlusion and higher global recall than both 3D baselines at intermediate scene states. Ablations show that the full In4Graph model achieves higher global and temporal recall than variants with a shared encoder or one-way exchange.
\end{abstract}

\begin{links}
    \link{Code and dataset}{https://github.com/AutoCompSysLab/In4Graph}
    \link{Extended version}{https://arxiv.org/abs/2612.04994}
\end{links}

\section{Introduction}
\label{sec:introduction}

\begin{figure*}[t]
\centering
\includegraphics[width=0.95\textwidth]{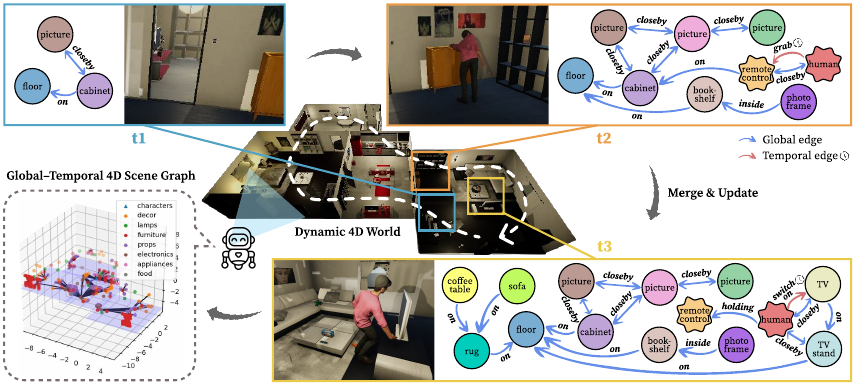}
\caption{Task overview. From $t_1$ to $t_3$, newly observed objects are merged into the graph, global edges are updated to the current scene state, and temporal edges mark the human--object relations active at each frame. Scalloped outlines indicate motion.}
\label{fig:teaser}
\end{figure*}

A person picks up a remote control and turns on a television.
Recognizing these actions is not enough for an embodied agent: it also needs a model of the room that persists as its view changes, so that it knows both \emph{what is true now} and \emph{what happened, to which objects, and when}.
Scene graphs provide a structured representation of objects and their relations that supports search, manipulation, and planning \cite{rw_rana2023sayplan,rw_gu2024conceptgraphs,rw_werby2024hovsg}.

Existing work largely treats the two capabilities separately.
3D scene graph methods build graphs from reconstructed scenes \cite{armeni2019scenegraph,wald2020learning} or incrementally from sequential observations \cite{kim2020scenegraph,wu2021scenegraphfusion,wu2023monossg}, but mainly model scene structure rather than ongoing human--object interactions; a graph that only accumulates observations can retain stale relations after an object moves.
Video and 4D scene graph methods instead focus on modeling interactions across frames \cite{ji2020actiongenome,cong2021sttran,yang2023psg4d,nguyen2025motion}, rather than incrementally maintaining a persistent global scene graph of the environment.
\emph{How can an agent maintain a global understanding of the environment while recognizing the interactions that unfold within it?}

Bridging this gap is difficult for two reasons. First, the two kinds of relations have different temporal requirements: scene-state relations such as \emph{on} require persistent estimates even when their objects are out of view, whereas brief, sparse interactions such as \emph{grab} must be recognized as they occur. Second, they are interdependent: an interaction can end a stable relation, as when a remote is picked up from a cabinet, and the global scene estimate provides context about objects near a person even when those objects are occluded. These differences and dependencies motivate distinct representations with information exchange between the two tasks.

We address this question through \emph{incremental global--temporal 4D scene graph generation} from streaming 3D observations.
As illustrated in Figure~\ref{fig:teaser}, the graph accumulates observed objects as persistent nodes, and its edges are of two kinds: \emph{global} edges describe the current scene state and are updated as it changes, while \emph{temporal} edges mark the human--object relations active at each frame.
We introduce \textbf{In4Graph}, in which a global and a temporal branch predict the two kinds of edges in separate predicate spaces while sharing object identities.
An object memory keeps previously observed objects and their estimated positions, giving both branches context about objects that are out of view or occluded.
The temporal branch reasons causally over the human actor and its nearby objects to recognize interactions as they occur, while the global branch averages each relation's evidence over frames and resets it when either object moves, so that stale relations are not retained.
The branches exchange information in both directions: global scene context informs interaction recognition, and temporally refined object features update global node representations.

We also introduce \textsc{Virtual4DSG}, a benchmark of \numSeq\ sequences (about \numFrames\ frames) generated in VirtualHome \cite{puig2018virtualhome} from \numScenes\ household scenes.
It pairs global relations (scene state) with temporal relations (human--object event intervals) using shared object identities, supporting joint evaluation, including temporal prediction under occlusion and global prediction as the scene changes.

Our contributions are threefold:
\begin{itemize}[
    leftmargin=1em,
    labelsep=0.4em,
    noitemsep,
    topsep=0pt
]
    \item We formulate incremental global--temporal 4D scene graph generation and introduce \textsc{Virtual4DSG}, a benchmark with paired global and temporal annotations.
    \item We propose \textbf{In4Graph}, a dual-branch framework that couples global and temporal relation prediction through a shared object memory and bidirectional exchange while keeping their predicate spaces separate.
    \item We show that In4Graph achieves higher global and temporal scan-level recall than adapted 3D and 4D baselines, including the highest temporal recall at every target-occlusion level; ablations support separate branches coupled by bidirectional exchange.
\end{itemize}

\section{Related Work}
\label{sec:related_work}

\paragraph{Image and video scene graphs.}
Scene graph generation (SGG) began with single images, predicting objects and their relations \cite{rw_krishna2017visualgenome,rw_xu2017imp,rw_zellers2018motifs}. Video SGG extends these relations across time, either over object trajectories and temporal intervals \cite{rw_shang2017vidvrd,rw_shang2019vidor} or frame by frame for human--object pairs \cite{ji2020actiongenome,qiu2023virtualhag,rai2021homage}. Its models use long-range video context, spatial--temporal transformers, and end-to-end set prediction \cite{rw_liu2020globalcontext,cong2021sttran,rw_zheng2022vrdformer,wang2024oed}. All of them, however, reason in the image plane and maintain no persistent 3D scene state, even when they update the graph online \cite{chen2025diffvsgg}.

\paragraph{3D and embodied scene graphs.}
3D scene graphs represent the persistent structure of an environment. They are derived from complete 3D reconstructions \cite{armeni2019scenegraph,wald2020learning,rw_zhang2021edge,rw_wang2023vlsat}, built incrementally from RGB-D or monocular streams \cite{kim2020scenegraph,wu2021scenegraphfusion,wu2023monossg}, or constructed in real time by robot perception systems \cite{hughes2022hydra}. Foundation models add open-vocabulary semantics to them \cite{rw_gu2024conceptgraphs,rw_koch2024open3dsg,rw_werby2024hovsg}. These methods, however, target static scenes. Because incremental ones do not model object motion, a stale relation can remain in the graph after one of its objects moves. For changing environments, other systems track humans \cite{rosinol2020dynamic}, model long-term scene change \cite{schmid2024khronos}, or update the graph during interaction \cite{jiang2025roboexp,yan2025dovsg}. Yet they register scene changes rather than predicting which human--object interactions occur and when.

\paragraph{Dynamic and 4D scene graphs.}
4D scene graphs model objects and their relations in 3D over time. PSG-4D defines one graph per RGB-D or point-cloud clip, with panoptic entities, tracks, and relations over time intervals \cite{yang2023psg4d}. Its model, PSG4DFormer, takes the whole clip as input, as do later models that add motion-aware contrastive learning or 2D-to-4D transfer \cite{nguyen2025motion,wu2025learning4d}. None builds the graph incrementally. Operating-room scene graph generation predicts one graph per time point, but from multi-view cameras mounted in the room \cite{ozsoy2022fourDOR,ozsoy2025mmor}. Neither formulation separates states from events: both kinds of relation share one predicate space.

Two recent works relate interactions to a persistent scene, but both operate offline. For query answering, the Event-Grounding Graph links each event to the objects it involves in a spatial graph and describes events with free-form captions \cite{nguyen2026egg}. World scene graph generation retains temporarily unobserved objects in a world-frame graph, but its benchmark covers only human--object relations, not the object--object relations that describe the scene state \cite{peddi2026worldsg}. Our task instead requires joint, causal prediction of global scene-state relations, including those between objects, and frame-wise temporal human--object relations from streaming 3D observations, as distinct outputs that share object identities.

\section{\textsc{Virtual4DSG} Benchmark}
\label{sec:dataset}

\begin{figure}[t]
\centering
\includegraphics[width=0.95\columnwidth]{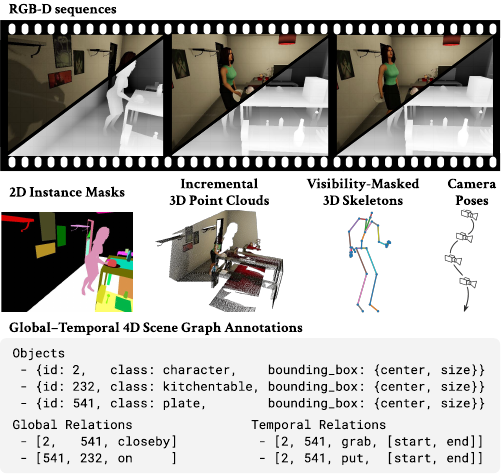}
\caption{Overview of \textsc{Virtual4DSG}. Each sequence provides synchronized RGB-D frames, 2D instance masks, incremental 3D point clouds, visibility-masked 3D human skeletons, and camera poses. Persistent object identities tie these observations to the annotations: objects, global relations, and temporal relations with start and end frames.}
\label{fig:dataset_overview}
\end{figure}

None of the prior benchmarks in Table~\ref{tab:dataset_comparison} jointly evaluates global scene-state relations and temporal human--object relations on shared object identities in 3D streams. \textsc{Virtual4DSG} provides this paired supervision (Figure~\ref{fig:dataset_overview}), so the two outputs can be evaluated together rather than as separate mapping and event-recognition tasks.

\paragraph{Construction and scale.}
We modify VirtualHome \cite{puig2018virtualhome} to generate \numSeq\ RGB-D sequences (\seqLenMean\ frames on average) from \numScenes\ household scenes: about \numFrames\ frames, \numClasses\ object classes, \numGlobalPred\ global predicates, \numTemporalPred\ temporal predicates, and \bothRelationTotal\ event intervals. Every sequence has its own randomized object arrangement and camera trajectory. Global labels are stative relations describing the scene state (e.g., \emph{on} and \emph{closeby}), including human--object states such as \emph{sitting}. They are recorded for the initial scene and at every simulator state update, including the end of each event, so intermediate scene states can be evaluated. Temporal labels mark the start and end frames of active interactions (e.g., \emph{grab} and \emph{sit}). Scene-disjoint train/validation/test splits contain \numScenesTrain/\numScenesVal/\numScenesTest\ scenes and \numSeqTrain/\numSeqVal/\numSeqTest\ sequences (\emph{scans}). Supplementary Sec.~A (after the references) gives generation details and statistics, including predicate distributions.

\paragraph{Paired supervision and visibility.}
Of all events, \bothRelationPct\% (\bothRelationBoth/\bothRelationTotal) involve a pair also in the final-state global graph. This partial pair overlap motivates exchanging context through shared objects, while the different semantics and scale of states and events (on average \relPerSeqG\ final-state relations versus \evPerSeq\ events per sequence) motivate separate prediction branches. Exact per-frame simulator visibility supports evaluation when previously observed targets are occluded or out of view, including stratification by target occlusion.

\begin{table*}[t]
\centering
\small
\setlength{\tabcolsep}{3.0pt}
\begin{tabular*}{\textwidth}{@{\extracolsep{\fill}}lllccc@{}}
\toprule
& \multicolumn{3}{c}{\textbf{Annotations}}
& \multicolumn{2}{c}{\textbf{Evaluation}} \\
\cmidrule(lr){2-4}\cmidrule(l){5-6}
\textbf{Benchmark}
& \textbf{Scene relations}
& \textbf{Temporal relations}
& \textbf{Human pose}
& \textbf{Joint G/T}
& \textbf{Partial observation} \\
\midrule
3DSSG \cite{wald2020learning} & 3D scan graph     & --         & --       & -- & -- \\
VirtualHAG \cite{qiu2023virtualhag} & --                & Frame-wise (2D) & --   & -- & -- \\
4D-OR \cite{ozsoy2022fourDOR} & 3D frame graphs   & Frame-wise & $\checkmark$ & -- & -- \\
PSG-4D \cite{yang2023psg4d} & 3D relation tubes & Intervals  & --       & -- & -- \\
ActionGenome4D \cite{peddi2026worldsg} & --                & Frame-wise & --       & -- & $\checkmark$\textsuperscript{c} \\
\midrule
\textbf{\textsc{Virtual4DSG} (Ours)}
& \textbf{3D scene-state graphs}\textsuperscript{a}
& \textbf{Intervals}
& $\boldsymbol{\checkmark}$\textsuperscript{b}
& $\boldsymbol{\checkmark}$
& $\boldsymbol{\checkmark}$\textsuperscript{d} \\
\bottomrule
\end{tabular*}
\caption{Annotations and evaluation support of benchmarks for global--temporal scene understanding. \emph{Scene relations} describe the scene state and include object--object relations. \emph{Joint G/T} evaluation scores global scene-state relations and temporal human--object relations as distinct targets linked by shared object identities. \emph{Partial observation} evaluation scores currently non-visible objects or reports results by visibility; occlusion in the data alone does not qualify. -- indicates not provided or reported. \textsuperscript{a}Recorded for the initial scene and at every simulator state update. \textsuperscript{b}Visibility-masked simulator skeletons. \textsuperscript{c}Relations involving objects not visible in the current frame. \textsuperscript{d}Evaluation includes previously observed targets that are currently occluded or out of view; temporal results are reported by target-occlusion level (Table~\ref{tab:occlusion}).}
\label{tab:dataset_comparison}
\end{table*}

\section{Method}
\label{sec:method}

\begin{figure*}[t]
\centering
\includegraphics[width=0.95\textwidth]{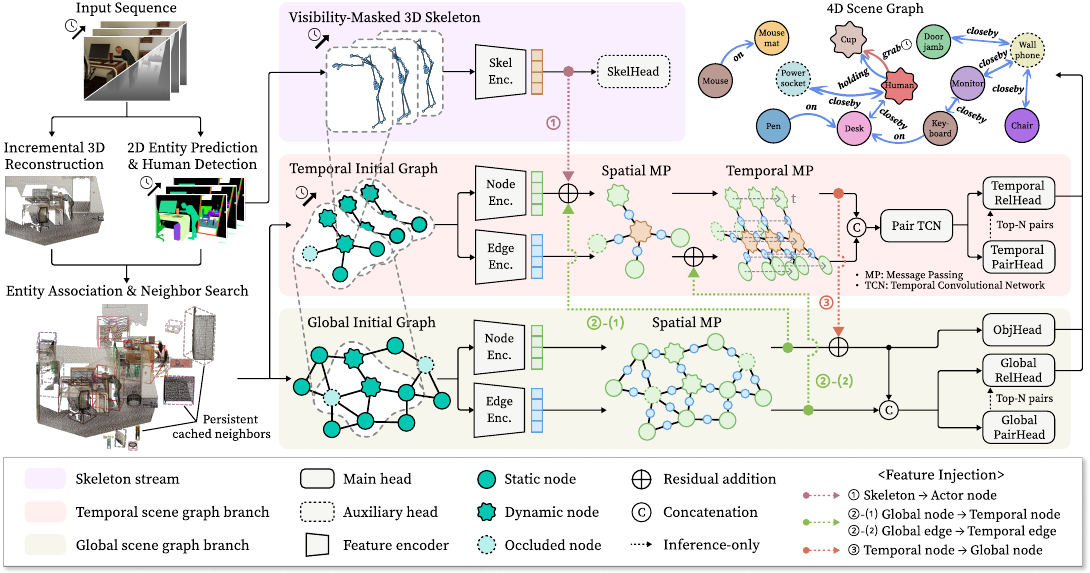}
\caption{Technical overview of In4Graph. After entity association, a shared object memory yields a global and an actor-centered temporal initial graph, from which the two branches predict the 4D scene graph. Numbered arrows mark the feature-injection paths (Sec.~\ref{sec:feature_exchange}). Occluded nodes are unobserved objects kept as persistent cached neighbors. SkelHead is an auxiliary head used only in training. Object segments, identities, and skeletons come from the simulator (Sec.~\ref{sec:exp_setup}).}
\label{fig:overview}
\end{figure*}

Given a stream of 3D observations $\{O_t\}_{t\geq1}$, each a posed RGB-D frame with object segments and the actor's 3D skeleton, the task is to predict object classes and two kinds of relations: (i) global relations that reflect the current scene state and (ii) temporal human--object relations with the frames in which each is active. \textbf{In4Graph} extends an incremental 3D backbone into a dual-branch global--temporal framework (Figure~\ref{fig:overview}). Branch-specific initial graphs, built from a shared object memory with a rule-based hidden-object policy, separate state and event reasoning (Sec.~\ref{sec:geometric_graph}). Asymmetric bidirectional exchange couples the branches (Sec.~\ref{sec:feature_exchange}), and each branch has its own pair selection and score aggregation (Sec.~\ref{sec:pair_prediction}). The incremental backbone follows MonoSSG \cite{wu2023monossg} in its entity association, node and edge encoders, and object--keyframe visibility and proximity-based neighbor graphs, with adapted keyframe handling. Spatial message passing (Spatial MP) uses the feature-wise attention network (FAN) of SceneGraphFusion \cite{wu2021scenegraphfusion}. Training (Sec.~\ref{sec:learning_inference}) and inference are both causal: temporal operators use only current and past frames, the global branch uses current or cached observations, and predictions are made at keyframes selected based on camera motion and actor-joint visibility. Here, $t$ indexes the original frames, and the graph branches receive no input at non-keyframes. Further implementation details of each component are given in supplementary Sec.~D. Node and edge features are $h^b_{i,t}$ and $e^b_{ij,t}$ for $b\in\{G,T\}$.

\subsection{Shared Object Memory and Branch-Specific Initial Graphs}
\label{sec:geometric_graph}

At each keyframe, a shared object memory yields a broad global initial graph for scene-state relations and, when the actor is visible and estimated to be moving, an actor-centered temporal initial graph for temporal relations. Each graph consists of nodes and candidate pairs, i.e., the directed pairs that its branch scores. Object segments are associated across keyframes into persistent identities, and the memory stores a descriptor and a spatial estimate for each object. Its observations update both, and while it is unobserved (occluded or out of view), a rule-based \emph{hidden-object policy} maintains the spatial estimate. We expand the axis-aligned bounding box (AABB) $B_{i,t}$ of each estimate by a radius $r_{\mathrm{rec}}=\rRec$\,m:
\begin{equation}
    \bar B_{i,t}
    =\operatorname{Expand}\bigl(B_{i,t},r_{\mathrm{rec}}\bigr).
    \label{eq:expanded_aabb}
\end{equation}
Two objects are geometric neighbors when their expanded boxes overlap:
\begin{equation}
    \mathcal A_t
    =\bigl\{\{i,j\}:i\neq j,\;\bar B_{i,t}\cap\bar B_{j,t}\neq\varnothing\bigr\}.
    \label{eq:aabb_graph}
\end{equation}
Let $\mathcal N_t(i)$ denote the neighbors of $i$. Because most relations hold between nearby objects, both graphs restrict candidate pairs to geometric neighbors, which leaves fewer pairs to score. Unobserved neighbors, which we call \emph{persistent cached neighbors}, can still participate in candidate pairs.

\paragraph{Hidden-object policy.}
Using causal motion and pose cues, the policy retains an object's estimate unless the object was estimated to be moving and near a hand at its last observation. Such an object is treated as attached to that hand, and its estimate follows the displacement of the hand joint, or of the elbow when the hand is not visible (supplementary Sec.~D.4).

\paragraph{Global initial graph.}
This graph is anchored on the objects visible at keyframe $t$, $\mathcal V_t^{\mathrm{vis}}$. It contains the anchors, their neighbors, and the overlapping pairs among these nodes,
\begin{align}
    \mathcal V_t^G
    &=\mathcal V_t^{\mathrm{vis}}
      \cup\bigcup_{i\in\mathcal V_t^{\mathrm{vis}}}\mathcal N_t(i),
    \label{eq:global_nodes}\\
    \mathcal P_t^G
    &=\operatorname{Dir}
      \bigl(\{\{i,j\}\in\mathcal A_t:i,j\in\mathcal V_t^G\}\bigr),
    \label{eq:global_pairs}
\end{align}
where $\operatorname{Dir}(\cdot)$ converts each undirected overlap into both directed subject--object candidates.

\paragraph{Temporal initial graph.}
\emph{Dynamicity} $d_{i,t}\in\{0,1\}$ indicates whether node $i$ (an object or the actor) is estimated to be moving at frame $t$. The estimate is causal and uses point-cloud and skeleton histories (supplementary Sec.~D.3). This graph is built only when the actor $c$, whose identity comes with the skeleton input, is visible and $d_{c,t}=1$. It contains the actor and its geometric neighbors, with directed candidate pairs from the actor to each neighbor:
\begin{align}
    \mathcal V_t^T&=\{c\}\cup\mathcal N_t(c),
    \label{eq:temporal_nodes}\\
    \mathcal P_t^T&=\{(c,j):j\in\mathcal N_t(c)\}.
    \label{eq:temporal_pairs}
\end{align}
Because a visible actor also anchors the global initial graph, the temporal initial graph is always a subgraph of the global one.

\subsection{Asymmetric Bidirectional Exchange}
\label{sec:feature_exchange}

The branches exchange features in both directions, but asymmetrically (Figure~\ref{fig:overview}): global context enters the temporal branch at every object node and edge, whereas temporal context returns only to the global nodes of candidate interaction targets, whose states may change during interactions.

\paragraph{Branch encoders.}
Both branches use the same spatial encoder architecture with separate trainable parameters. Image crops are encoded with a frozen ResNet-18 \cite{he2016deep} to initialize node features. Point-cloud features are added through a geometric gate before each message-passing layer, and each edge is initialized from the relative position and size of its two objects. The global branch applies Spatial MP over $\mathcal P_t^G$ to produce contextualized node and edge features $h^G_{i,t}$ and $e^G_{ij,t}$. The temporal branch applies frame-wise Spatial MP followed by temporal message passing (Temporal MP), which runs causal temporal convolutions over node and injected edge features and outputs $h^T_{i,t}$ and $\tilde e^T_{ij,t}$.

\paragraph{Skeleton encoder.}
Body motion is a direct cue for human--object interaction, so the actor's skeleton enters the temporal branch through a causal encoder, $z^S_{c,t}=f_S(P^S_{c,t-L:t})$, where $P^S$ is the visibility-masked 3D skeleton and $L$ is the number of past frames it sees. We build $f_S$ from CoS-TR \cite{hedegaard2023continual}, a continual (frame-by-frame) skeleton-based action recognition model, and remove its original sequence-level pooling, which serves clip-level prediction, to obtain per-frame embeddings. The encoder is trained jointly with In4Graph through the auxiliary SkelHead loss $\mathcal L_{\mathrm{skel}}$ (Sec.~\ref{sec:learning_inference}).

\paragraph{Global-to-temporal injection.}
Before Spatial MP in the temporal branch, each object node receives the global feature of the same object (path~\cnum{2}-(1)), while the actor node instead receives its skeleton embedding (path~\cnum{1}). The initial temporal node feature $h^{T,0}_{i,t}$ becomes
\begin{equation}
\begin{split}
    &\bar h^{T,0}_{i,t}
    =h^{T,0}_{i,t}
    +\mathbf{1}[i\neq c]\,
      \alpha^V_{G\rightarrow T}\odot\mathrm{LN}(W^V_{G\rightarrow T}h^G_{i,t})\\
    &\quad+\mathbf{1}[i=c]\,\alpha_{S\rightarrow T}\odot\mathrm{LN}\bigl(\mathrm{MLP}_{S\rightarrow T}([h^{T,0}_{c,t};\mathrm{sg}(z^S_{c,t})])\bigr),
\end{split}
    \label{eq:node_injection}
\end{equation}
where the $\alpha$ terms are learnable per-channel vectors, $\mathrm{LN}$ is LayerNorm without affine parameters, and $\mathrm{sg}(\cdot)$ is a stop-gradient on the skeleton embedding (Sec.~\ref{sec:learning_inference}). After Spatial MP and before Temporal MP, each temporal edge receives the global edge feature of the same directed pair (path~\cnum{2}-(2)):
\begin{equation}
    \bar e^T_{ij,t}
    =e^T_{ij,t}
    +\alpha^E_{G\rightarrow T}\odot\mathrm{LN}(W^E_{G\rightarrow T}e^G_{ij,t}).
    \label{eq:edge_injection}
\end{equation}
Node injection thus brings persistent object appearance and neighborhood context into within-frame reasoning, and edge injection conditions how each pair representation evolves over time.

\paragraph{Temporal-to-global injection.}
Path~\cnum{3} updates the global nodes of the candidate interaction targets, i.e., the objects that have appeared in the temporal initial graph. For each such object $i$, let $t_i^\star=\max\{\tau\le t:i\in\mathcal V_\tau^T\}$ denote the latest frame up to $t$ with an available refined temporal representation, so that an object keeps its most recent temporal context after leaving the temporal initial graph. Its global node is updated as
\begin{equation}
    \tilde h^G_{i,t}
    =h^G_{i,t}
    +\alpha^V_{T\rightarrow G}\odot\mathrm{LN}(W^V_{T\rightarrow G}h^T_{i,t_i^\star}),
    \label{eq:temporal_to_global}
\end{equation}
and all other nodes, including the actor, keep $\tilde h^G_{i,t}=h^G_{i,t}$. The object classifier (ObjHead) uses $\tilde h^G_{i,t}$, and the global pair and relation heads (Global PairHead and RelHead; Sec.~\ref{sec:pair_prediction}) take the original global edge feature $e^G_{ij,t}$ concatenated with the updated endpoint features. Temporal context thus reaches global pair and relation prediction without a separate edge update.

\subsection{Pair and Relation Prediction}
\label{sec:pair_prediction}

Many candidate pairs in the initial graphs have no semantic relation. Each branch therefore has a binary PairHead, which scores whether a candidate pair has any relation, and a separate predicate classifier (RelHead), which at inference receives only the top-scoring pairs.

\paragraph{Global PairHead.}
For a directed global pair $(i,j)$, a linear classifier on its edge and endpoint features gives the pair probability $s^G_{ij,t}$:
\begin{equation}
\begin{split}
    x^G_{ij,t}&=[e^G_{ij,t};\tilde h^G_{i,t};\tilde h^G_{j,t}],\\
    s^G_{ij,t}&=\sigma\bigl(w_G^\top x^G_{ij,t}+b_G\bigr).
\end{split}
    \label{eq:global_pair_score}
\end{equation}
A candidate global pair is positive when it has at least one ground-truth (GT) global predicate.

\paragraph{Temporal PairHead.}
Whether a pair is interacting depends on the actor's motion and on how the pair has evolved over recent frames. Temporal PairHead therefore combines each pair's node and edge features with the actor's context through a learned gate and a residual MLP, and a dilated causal temporal convolution (Pair TCN) over the resulting pair sequence gives the pair probability $s^T_{ij,t}$. A candidate temporal pair is positive at frame $t$ when a GT temporal predicate is active for it at $t$. Temporal RelHead operates on the same temporally refined pair representation.

\paragraph{Pair selection.}
During training, the PairHead and RelHead of a branch are applied to the same per-frame set of all positive candidate pairs and randomly sampled other candidates, so RelHead learns from positive candidates regardless of PairHead's selection. At inference, PairHead instead scores all candidate pairs of each frame and passes only the top-$N_b$ pairs by current pair probability to RelHead,
\begin{equation}
\begin{split}
    \widehat{\mathcal P}_t^G
    &=\operatorname{TopN}(\mathcal P_t^G,s_t^G;N_G),\\
    \widehat{\mathcal P}_t^T
    &=\operatorname{TopN}(\mathcal P_t^T,s_t^T;N_T).
\end{split}
    \label{eq:pair_topn}
\end{equation}

\paragraph{Global score aggregation.}
Global RelHead outputs independent sigmoid probabilities, because several stative relations can hold for one pair (e.g., \emph{sitting} and \emph{closeby}). Each probability is averaged over the frames since the last estimated movement of either endpoint, which preserves evidence for unchanged relations while discarding scores from before the movement. For a given predicate, let $q_{ij,\tau}$ be its probability for pair $(i,j)$ at frame $\tau$, $\ell_{i,t}$ the last frame up to $t$ with $d_{i,\tau}=1$ (1 if none), tracked even when the pair is not selected, and $\mathcal T_{ij,t}$ the frames in $[\max(\ell_{i,t},\ell_{j,t}),t]$ at which the pair is selected. Then
\begin{equation}
    \bar q_{ij,t}=\frac{1}{|\mathcal T_{ij,t}|}\sum_{\tau\in\mathcal T_{ij,t}}q_{ij,\tau},\quad \mathcal T_{ij,t}\neq\varnothing.
    \label{eq:movement_reset_average}
\end{equation}
Pairs with $\mathcal T_{ij,t}=\varnothing$ are omitted from the output.

\paragraph{Temporal score aggregation.}
Temporal RelHead outputs a softmax over the temporal predicates $\mathcal R^T$ and \emph{none} ($r_\varnothing$), since at most one interaction is active for a pair at a frame. Each predicate's scan-level score is the running maximum over the selected frames at which it is the softmax winner, so a short event is not diluted by inactive frames:
\begin{equation}
\hat r^T_{ijr,t}=\max\Bigl\{\hat r^T_{ijr,t-1},
\mathbf{1}[r=\Omega_{ij,t}]p^T_{ijr,t}\Bigr\},
\label{eq:temporal_rel_max}
\end{equation}
where $p^T_{ijr,t}$ is the softmax probability of $r$, $\Omega_{ij,t}=\arg\max_{r'\in\mathcal R^T\cup\{r_\varnothing\}} p^T_{ijr',t}$, and $\hat r^T_{ijr,0}=0$. The same winner defines a binary activity mask $\hat m_{ijr,t}=\mathbf{1}[\Omega_{ij,t}=r]$ that marks the frames at which $r$ is predicted active for the pair, and a pair that is not selected at a frame is inactive. Event intervals are thus read from these masks rather than regressed as boundaries, so an event can be reported while it is still in progress.

\paragraph{Scan-level output.}
Pairs selected at different frames are merged over the scan and capped again at $N_b$ by each pair's highest aggregated relation score (Eqs.~\eqref{eq:movement_reset_average}--\eqref{eq:temporal_rel_max}), so the scan-level output keeps the same pair budget as each frame. Within the selected pairs, triplet ranking uses relation scores rather than pair scores, since pair probability indicates only whether some relation exists, not which predicate holds (Sec.~\ref{sec:exp_setup}).

\subsection{Training}
\label{sec:learning_inference}

All branches and heads are trained jointly by minimizing the weighted sum $\mathcal L=\sum_k\lambda_k\mathcal L_k$ of node, global relation and pair ($\mathrm{gr}$, $\mathrm{gp}$), temporal relation and pair ($\mathrm{tr}$, $\mathrm{tp}$), span, and SkelHead ($\mathrm{skel}$) losses. Each scan is processed in a single causal forward pass, so the prediction at frame $t$ is the same as when the model is run on the prefix ending at $t$. At each keyframe, computation proceeds once from the global encoder through the temporal branch to the global heads. Because neither exchange direction uses a stop-gradient, each branch also learns from the other's losses: the temporal losses update the global encoder through global-to-temporal injection, and the global losses update the temporal encoder and Temporal MP through temporal-to-global injection.

The global pair and relation losses take their targets from the final-state graph, on which the global branch is evaluated (Sec.~\ref{sec:exp_setup}). Global relations are states, so a pair's final-state labels hold once neither endpoint moves again. The losses are applied from the last estimated movement of either endpoint onward, the window that Eq.~\eqref{eq:movement_reset_average} averages at the end of a scan. Temporal relations are events with a start and an end, so their pair and relation losses use frame-wise targets. Because frame-wise cross entropy scores each frame independently, we add to Temporal RelHead a soft temporal-IoU (span) loss that measures the overlap between predicted probabilities and the GT activity mask, without a boundary head. For each GT (actor, object, predicate) key, let $p_t$ be the softmax probability of the predicate and $m_t\in\{0,1\}$ the union of the key's interval masks:
\begin{equation}
    \mathcal L_{\mathrm{span}}
    =1-\frac{\sum_t p_tm_t}
    {\sum_t m_t+\sum_t p_t(1-m_t)+\epsilon}.
    \label{eq:soft_tiou_loss}
\end{equation}

The skeleton encoder is supervised by an auxiliary, training-only SkelHead, a linear classifier that predicts from $z^S_{c,t}$ the actor's active temporal predicate or \emph{none}, since at most one (pair, predicate) is active per actor and frame in \textsc{Virtual4DSG}. Because of the stop-gradient in Eq.~\eqref{eq:node_injection}, $\mathcal L_{\mathrm{skel}}$ is the only loss that updates the skeleton encoder, and the SkelHead logits are not fed back to the graph.

\begin{table*}[t]
\centering
\small
\setlength{\tabcolsep}{0.6mm}
\begin{tabular*}{\textwidth}{@{\extracolsep{\fill}}lcccccccccc@{}}
\toprule
\multirow{3.4}{*}{\textbf{Method}}
& \multicolumn{5}{c}{\textbf{(a) Global-state scene graph prediction}}
& \multicolumn{5}{c}{\textbf{(b) Temporal-event scene graph prediction}} \\
\cmidrule(lr){2-6} \cmidrule(l){7-11}
& \multirow{2.3}{*}{\textbf{GP}} & \multicolumn{2}{c}{\textbf{Pair-level R/mR}} & \multicolumn{2}{c}{\textbf{Scan-level R/mR}}
& \multirow{2.3}{*}{\textbf{TP}} & \multicolumn{2}{c}{\textbf{Pair-level R/mR}} & \multicolumn{2}{c}{\textbf{Scan-level R/mR}} \\
\cmidrule(lr){3-4} \cmidrule(lr){5-6} \cmidrule(lr){8-9} \cmidrule(l){10-11}
& & @\Kpa & @\Kpb & @\KGa & @\KGb & & @\Kpa & @\Kpb & @\KTa & @\KTb \\
\midrule
\multicolumn{11}{l}{\textit{\textbf{Global 3D SGG}}} \\
\hspace{2mm}SGFN & \underline{\sgfnGP} & \underline{\sgfnGpaR}/\underline{\sgfnGpaMR} & \underline{\sgfnGpbR}/\underline{\sgfnGpbMR} & \underline{\sgfnGsAR}/\sgfnGsAMR & \underline{\sgfnGsBR}/\underline{\sgfnGsBMR} & \underline{\sgfnTP} & \sgfnTpaR/\sgfnTpaMR & \sgfnTpbR/\sgfnTpbMR & \sgfnTsAR/\sgfnTsAMR & \sgfnTsBR/\sgfnTsBMR \\
\hspace{2mm}MonoSSG & \monoGP & \monoGpaR/\monoGpaMR & \monoGpbR/\monoGpbMR & \monoGsAR/\underline{\monoGsAMR} & \underline{\monoGsBR}/\monoGsBMR & \underline{\monoTP} & \monoTpaR/\monoTpaMR & \monoTpbR/\monoTpbMR & \monoTsAR/\monoTsAMR & \monoTsBR/\monoTsBMR \\
\midrule
\multicolumn{11}{l}{\textit{\textbf{Temporal 4D SGG}}} \\
\hspace{2mm}PSG4DFormer & \psgGP & \psgGpaR/\psgGpaMR & \psgGpbR/\psgGpbMR & \psgGsAR/\psgGsAMR & \psgGsBR/\psgGsBMR & \psgTP & \underline{\psgTpaR}/\underline{\psgTpaMR} & \underline{\psgTpbR}/\underline{\psgTpbMR} & \underline{\psgTsAR}/\underline{\psgTsAMR} & \underline{\psgTsBR}/\underline{\psgTsBMR} \\
\hspace{2mm}MACL$^\dagger$ & \maclGP & \maclGpaR/\maclGpaMR & \maclGpbR/\maclGpbMR & \maclGsAR/\maclGsAMR & \maclGsBR/\maclGsBMR & \maclTP & \maclTpaR/\maclTpaMR & \maclTpbR/\maclTpbMR & \maclTsAR/\maclTsAMR & \maclTsBR/\maclTsBMR \\
\midrule
\multicolumn{11}{l}{\textit{\textbf{Global--Temporal 4D SGG}}} \\
\hspace{2mm}In4Graph (ours) & \textbf{\oursGP} & \textbf{\oursGpaR}/\textbf{\oursGpaMR} & \textbf{\oursGpbR}/\textbf{\oursGpbMR} & \textbf{\oursGsAR}/\textbf{\oursGsAMR} & \textbf{\oursGsBR}/\textbf{\oursGsBMR} & \textbf{\oursTP} & \textbf{\oursTpaR}/\textbf{\oursTpaMR} & \textbf{\oursTpbR}/\textbf{\oursTpbMR} & \textbf{\oursTsAR}/\textbf{\oursTsAMR} & \textbf{\oursTsBR}/\textbf{\oursTsBMR} \\
\bottomrule
\end{tabular*}
\caption{Main results on \textsc{Virtual4DSG} for (a) global-state and (b) temporal-event scene graph prediction. R/mR evaluate complete subject--predicate--object triplets. GP and TP denote global and temporal pair recall at $N_G=\budgetG$ and $N_T=\budgetT$; temporal triplet matches additionally require temporal IoU (tIoU) $\geq 0.5$. Best and second-best results are bold and underlined. $^\dagger$See Sec.~\ref{sec:exp_setup}. All values are percentages; differences quoted in the text are computed from unrounded values.}
\label{tab:main_results}
\end{table*}

\begin{figure*}[t]
\centering
\includegraphics[width=0.95\textwidth]{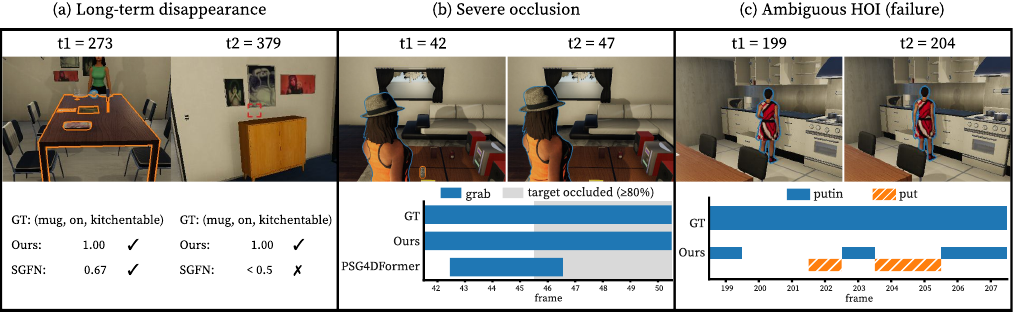}
\caption{Qualitative results against the strongest baselines in Table~\ref{tab:main_results}. (a) Long-term disappearance: the mug on the table is visible at $t_1$ but occluded at $t_2$ (dashed box: cached location). In4Graph keeps (\emph{mug}, \emph{on}, \emph{kitchentable}) at both frames, whereas SGFN scores it below 0.5 at $t_2$ (\ding{51}/\ding{55}: score above/below 0.5). (b) Severe occlusion: during a \emph{grab} event, the target is at least 80\% occluded from frame 46 (shaded span). In4Graph predicts the event throughout, whereas PSG4DFormer stops after the first occluded frame. (c) Failure on an ambiguous interaction: during a \emph{putin} event, In4Graph intermittently predicts \emph{put} or no relation, fragmenting its \emph{putin} interval and lowering tIoU below 0.5. Bars show GT and predicted activity.}
\label{fig:qualitative}
\end{figure*}

\section{Experiments}
\label{sec:experiments}

\subsection{Experimental Setup}
\label{sec:exp_setup}
\paragraph{Controlled inputs.}
All experiments use the scene-disjoint splits of Sec.~\ref{sec:dataset}. To evaluate relation reasoning without confounding from upstream perception errors, every method receives the same object segments and identities and must predict object classes and relations. Per-frame reconstructions are precomputed from the RGB-D streams using only current and past frames, and each is segmented into per-object point clouds using simulator instance IDs, which also provide cross-frame correspondence. In addition, In4Graph uses the benchmark's visibility-masked simulator skeletons (Sec.~\ref{sec:dataset}), and Table~\ref{tab:crossbranch} ablates their injection.

\paragraph{Tasks and metrics.}
We call the GT triplets of each scan units. A global unit is a relation of the final-state graph, and a temporal unit is a human--object relation with its activity mask over the keyframes at which the actor is observed. Repeated events of the same triplet in a scan form one temporal unit. A unit is identified by its subject and object identities, their classes, and its predicate. We report two standard scene graph recall metrics. Pair-level R@K, as in 3D scene graph evaluation \cite{wald2020learning,wu2021scenegraphfusion}, ranks all class--predicate combinations of a selected pair by the product of its two object-class probabilities and the relation score, and a unit is recalled if its combination is among the top $K$, excluding the pair's other GT combinations so that they do not displace it. Scan-level R@K, as in 4D scene graph evaluation \cite{yang2023psg4d}, assigns each object its top-1 class and ranks the triplets of all selected pairs together by relation score, and a unit is recalled if it is among the top $K$ of its scan, with $K$ at or above the mean number of units per test scan (\gtPerScanG\ global, \gtPerScanT\ temporal). In both, a temporal unit also requires a temporal IoU (tIoU) of at least 0.5 between its predicted and GT masks, and units whose pair is not selected count as misses. R@K is the fraction of all test units that are recalled, pooled across scans, and mean recall (mR@K) averages it over predicates. To show how much pair selection alone limits recall, global and temporal pair recall (GP and TP) give the fraction of GT directed pairs that pair selection retains, regardless of predicates and classes, averaged over scans. Because the tIoU threshold does not show how accurate the intervals are, we also report the mean tIoU over temporal units that have a non-empty prediction with the correct identities, classes, and predicate, and temporal mAP, which also penalizes false positives.

\paragraph{Baselines and task adaptation.}
We compare In4Graph with two incremental 3D scene graph methods, SceneGraphFusion (SGFN) and MonoSSG \cite{wu2021scenegraphfusion,wu2023monossg}, and two 4D scene graph methods, PSG4DFormer \cite{yang2023psg4d} and MACL \cite{nguyen2025motion}. For MACL$^\dagger$, the authors' released code does not use the shuffle-based negative samples of the paper's contrastive loss (supplementary Sec.~B).

Each baseline family is designed for either global or temporal relation prediction, so we extend it to the other while keeping its architecture and prediction procedure. The 3D baselines learn from one static scene per scan, which shows a single time point, whereas the events of a scan occur at different times. We therefore train them on the final-state scene of each scan and, for each event, add a copy of the actor (and of the target, if it is movable) taken from an event frame, supervising the event's relation between them. At test time, they run incrementally like In4Graph and keep unobserved objects as candidates at their last observed position, without the hand attachment of its hidden-object policy (Sec.~\ref{sec:geometric_graph}). The offline 4D baselines learn each relation as a span over object feature tubes, so we give each final-state relation as a span that covers the whole sequence or starts at the end of the interaction that produces it (supplementary Sec.~D.5).

\paragraph{Candidate budgets.}
For evaluation, each method retains at most \budgetG\ global and \budgetT\ temporal pairs per scan, because recall can increase simply by retaining more pairs. In4Graph and the 4D baselines select pairs by proposal score, and the 3D baselines, which have no pair selector, by proximity in their neighbor graphs. Unlike the offline 4D baselines, In4Graph and the 3D baselines select pairs at every keyframe, so the pairs selected over a scan can exceed the budget and are capped again at the end of the scan (Sec.~\ref{sec:pair_prediction}).

\subsection{Main Results}
\label{sec:main_results}
\begin{table*}[t]
\centering
\small
\setlength{\tabcolsep}{0.6mm}
\begin{tabular*}{\textwidth}{@{\extracolsep{\fill}}lccccccccc@{}}
\toprule
\multirow{2.4}{*}{\textbf{Method}}
& \multicolumn{3}{c}{\textbf{0--33\%} ($n{=}\occUnitsA$)}
& \multicolumn{3}{c}{\textbf{33--67\%} ($n{=}\occUnitsB$)}
& \multicolumn{3}{c}{\textbf{67--100\%} ($n{=}\occUnitsC$)} \\
\cmidrule(lr){2-4}\cmidrule(lr){5-7}\cmidrule(l){8-10}
& \textbf{TP} & \textbf{Pair @\Kpa} & \textbf{Scan @\KTa}
& \textbf{TP} & \textbf{Pair @\Kpa} & \textbf{Scan @\KTa}
& \textbf{TP} & \textbf{Pair @\Kpa} & \textbf{Scan @\KTa} \\
\midrule
\multicolumn{10}{l}{\textit{\textbf{Global 3D SGG}}} \\
\hspace{2mm}SGFN & \underline{\sgfnOccATP} & \sgfnOccAPaR/\sgfnOccAPaMR & \sgfnOccAR/\sgfnOccAMR & \sgfnOccBTP & \sgfnOccBPaR/\sgfnOccBPaMR & \sgfnOccBR/\sgfnOccBMR & \underline{\sgfnOccCTP} & \sgfnOccCPaR/\sgfnOccCPaMR & \sgfnOccCR/\sgfnOccCMR \\
\hspace{2mm}MonoSSG & \underline{\monoOccATP} & \monoOccAPaR/\monoOccAPaMR & \monoOccAR/\monoOccAMR & \monoOccBTP & \monoOccBPaR/\monoOccBPaMR & \monoOccBR/\monoOccBMR & \underline{\monoOccCTP} & \monoOccCPaR/\monoOccCPaMR & \monoOccCR/\monoOccCMR \\
\midrule
\multicolumn{10}{l}{\textit{\textbf{Temporal 4D SGG}}} \\
\hspace{2mm}PSG4DFormer & \psgOccATP & \underline{\psgOccAPaR}/\underline{\psgOccAPaMR} & \underline{\psgOccAR}/\underline{\psgOccAMR} & \underline{\psgOccBTP} & \underline{\psgOccBPaR}/\underline{\psgOccBPaMR} & \underline{\psgOccBR}/\underline{\psgOccBMR} & \psgOccCTP & \underline{\psgOccCPaR}/\underline{\psgOccCPaMR} & \underline{\psgOccCR}/\underline{\psgOccCMR} \\
\hspace{2mm}MACL$^\dagger$ & \maclOccATP & \maclOccAPaR/\maclOccAPaMR & \maclOccAR/\maclOccAMR & \maclOccBTP & \maclOccBPaR/\maclOccBPaMR & \maclOccBR/\maclOccBMR & \maclOccCTP & \maclOccCPaR/\maclOccCPaMR & \maclOccCR/\maclOccCMR \\
\midrule
\multicolumn{10}{l}{\textit{\textbf{Global--Temporal 4D SGG}}} \\
\hspace{2mm}In4Graph (ours) & \textbf{\oursOccATP} & \textbf{\oursOccAPaR}/\textbf{\oursOccAPaMR} & \textbf{\oursOccAR}/\textbf{\oursOccAMR} & \textbf{\oursOccBTP} & \textbf{\oursOccBPaR}/\textbf{\oursOccBPaMR} & \textbf{\oursOccBR}/\textbf{\oursOccBMR} & \textbf{\oursOccCTP} & \textbf{\oursOccCPaR}/\textbf{\oursOccCPaMR} & \textbf{\oursOccCR}/\textbf{\oursOccCMR} \\
\bottomrule
\end{tabular*}
\caption{Temporal-event prediction across target-occlusion levels. Each temporal GT unit is assigned to a level by the target object's mean occluded fraction over its scored keyframes, counting out-of-view parts as occluded except in a few fallback cases (supplementary Sec.~A.4); $n$ is the number of test units. TP is temporal pair recall pooled over units, not averaged over scans as in Table~\ref{tab:main_results}. Pair @\Kpa\ and Scan @\KTa\ report pair- and scan-level R/mR with $\mathrm{tIoU}\geq0.5$. Bold/underline and $^\dagger$ follow Table~\ref{tab:main_results}. All values are percentages.}
\label{tab:occlusion}
\end{table*}

\begin{table}[tb]
\centering
\small
\begin{tabular*}{\columnwidth}{@{\extracolsep{\fill}}lccc@{}}
\toprule
\textbf{Method} & \textbf{Early} & \textbf{Middle} & \textbf{Late} \\
\midrule
SGFN & \intSgfnEarlyR/\underline{\intSgfnEarlyMR} & \intSgfnMidR/\underline{\intSgfnMidMR} & \intSgfnLateR/\intSgfnLateMR \\
MonoSSG & \underline{\intMonoEarlyR}/\intMonoEarlyMR & \underline{\intMonoMidR}/\intMonoMidMR & \underline{\intMonoLateR}/\underline{\intMonoLateMR} \\
In4Graph (ours) & \textbf{\intOursEarlyR}/\textbf{\intOursEarlyMR} & \textbf{\intOursMidR}/\textbf{\intOursMidMR} & \textbf{\intOursLateR}/\textbf{\intOursLateMR} \\
\bottomrule
\end{tabular*}
\caption{Global scan-level R/mR@\KGa\ at intermediate checkpoints, the frames at which a GT state graph is recorded, grouped into the early, middle, and late thirds of each scan's checkpoints (\numInterScans\ test scans with at least three events). Values are thus not directly comparable with Table~\ref{tab:main_results}. Bold/underline follow Table~\ref{tab:main_results}. All values are percentages.}
\label{tab:intermediate}
\end{table}

\begin{table}[tb]
\centering
\small
\setlength{\tabcolsep}{0.6mm}
\begin{tabular*}{\columnwidth}{@{\extracolsep{\fill}}ccccccc@{}}
\toprule
& \textbf{Branch} & $\boldsymbol{G\!\rightarrow\!T}$ & $\boldsymbol{T\!\rightarrow\!G}$ & \textbf{Skel.}
& \textbf{Global @\KGa} & \textbf{Temporal @\KTa} \\
\midrule
\cnum{1} & Single & -- & -- &  & \ablSharedNoSkelGR/\ablSharedNoSkelGMR & \ablSharedNoSkelTR/\ablSharedNoSkelTMR \\
\cnum{2} & Single & -- & -- & \checkmark & \ablSharedGR/\ablSharedGMR & \ablSharedTR/\ablSharedTMR \\
\midrule
\cnum{3} & Dual &  &  &  & \textbf{\ablNoneNoSkelGR}/\ablNoneNoSkelGMR & \ablNoneNoSkelTR/\ablNoneNoSkelTMR \\
\cnum{4} & Dual &  &  & \checkmark & \ablNoneGR/\ablNoneGMR & \ablNoneTR/\ablNoneTMR \\
\cmidrule{1-7}
\cnum{5} & Dual & \checkmark &  & \checkmark & \ablGtoTGR/\ablGtoTGMR & \ablGtoTTR/\ablGtoTTMR \\
\cnum{6} & Dual &  & \checkmark & \checkmark & \ablTtoGGR/\ablTtoGGMR & \underline{\ablTtoGTR}/\underline{\ablTtoGTMR} \\
\cmidrule{1-7}
\cnum{7} & Dual & \checkmark & \checkmark &  & \ablNoSkelGR/\textbf{\ablNoSkelGMR} & \ablNoSkelTR/\ablNoSkelTMR \\
\cnumb{8} & Dual & \checkmark & \checkmark & \checkmark & \underline{\ablBothGR}/\underline{\ablBothGMR} & \textbf{\ablBothTR}/\textbf{\ablBothTMR} \\
\bottomrule
\end{tabular*}
\caption{Encoder, feature-exchange, and skeleton ablations. \emph{Single} uses one shared encoder with separate global and temporal heads, and \emph{Dual} uses separate global and temporal branches. $G\!\rightarrow\!T$ and $T\!\rightarrow\!G$ mark the exchange directions and \emph{Skel.} marks skeleton injection; -- indicates not applicable, as exchange is undefined for a single branch. Row \cnumb{8} is the full In4Graph model. Global @\KGa\ and Temporal @\KTa\ report scan-level R/mR@\KGa\ and R/mR@\KTa. Best and second-best results are bold and underlined. All values are percentages.}
\label{tab:crossbranch}
\end{table}

\paragraph{Main comparison.}
In Table~\ref{tab:main_results}, In4Graph ranks first on every metric. It exceeds the strongest adapted baseline by \gainGlobalR\ points in global scan-level R@\KGa\ and by \gainTemporalR\ points in temporal R@\KTa\ (bootstrap 95\% confidence intervals in supplementary Sec.~D.5). Because some scans have more than $K$ units, temporal scan-level R@\KTa\ and R@\KTb\ are at most \ceilTa\% and \ceilTb\%, global R@\KGa\ at most \ceilGa\%, and R@\KGb\ is not limited (supplementary Sec.~D.1).
The 3D baselines come close to In4Graph in global R but recover almost no temporal relations, whereas the 4D baselines trail on both tasks despite predicting offline, so neither baseline family covers both tasks as adapted here.

\paragraph{Candidate selection.}
Under our joint-task adaptation, every baseline ranks one candidate list for both relation types. For MACL$^\dagger$, \maclGlobalOnly\% of the temporal pairs it retains have global but no temporal GT relations, which limits its temporal pair recall to \maclTP\%. With actor-centered temporal candidates at inference, MACL$^\dagger$ and PSG4DFormer raise their temporal R@\KTa\ from \maclTsAR\% and \psgTsAR\% to \maclActTsAR\% and \psgActTsAR\% (supplementary Sec.~B), which supports selecting global and temporal candidates separately, as In4Graph does.

\paragraph{Interval quality.}
The advantage extends beyond the tIoU threshold. Compared with PSG4DFormer, the strongest temporal baseline in Table~\ref{tab:main_results}, In4Graph predicts intervals for far more GT temporal units, overlaps them more closely, and keeps a much higher temporal mAP at tIoU thresholds from 0.3 to 0.7 (supplementary Table~S10), so its lead also holds when false positives are penalized.

\paragraph{Score aggregation.}
To check whether score aggregation explains the gap, we apply In4Graph's aggregation (Eqs.~\eqref{eq:movement_reset_average}--\eqref{eq:temporal_rel_max}) to the 3D baselines. Their global mR@\KGa\ rises from \sgfnGsAMR\% to \sgfnReadGsAMR\% (SGFN) and from \monoGsAMR\% to \monoReadGsAMR\% (MonoSSG), almost entirely through the rare states \emph{holding} and \emph{sitting}, but their temporal R@\KTa\ stays at or below \monoReadTsAR\%, so aggregation alone does not explain the gap (supplementary Sec.~B).

\paragraph{Qualitative results.}
Figure~\ref{fig:qualitative} illustrates (a) long-term disappearance, (b) severe occlusion, and (c) a failure with a fragmented predicted interval. Consistent with this failure, the error decomposition in supplementary Sec.~C, which applies no scan-level top-$K$ cutoff, shows that most missed temporal units have the correct relation but an inaccurate interval.

\subsection{Analysis and Ablation}
\label{sec:analysis}

\paragraph{Occlusion levels.}
Table~\ref{tab:occlusion} stratifies individual temporal GT units, rather than entire scans, by target occlusion. Recall does not always decrease with occlusion, because the levels also differ in predicate composition: \emph{sit} and \emph{switchon}, mostly with large targets, are common at the least occluded level, and \emph{grab} and \emph{putin} at the most occluded one (supplementary Sec.~B). In4Graph has the highest recall at every level. Its temporal pair recall stays at or above \oursOccTPmin\% across levels, so its pair selection covers nearly every GT pair even at the most occluded level.

\paragraph{Intermediate-time evaluation.}
An incremental system maintains its scene graph throughout the sequence, but final-state accuracy does not show whether this graph is correct before the end. On the \numInterScans\ test scans with at least three events, we evaluate the global graphs of the incremental methods, In4Graph and the 3D baselines, at each recorded state-graph checkpoint against the GT at that time, using only observations up to the checkpoint. In4Graph outperforms both 3D baselines in global R and mR in all three checkpoint groups (Table~\ref{tab:intermediate}), so its advantage is not limited to the final state.

\paragraph{Streaming training.}
Training the global branch instead on each scan's final accumulated scene, as the 3D baselines are trained (supplementary Sec.~D.2), lowers global R@\KGa\ and temporal R@\KTa\ from \oursGsAR/\oursTsAR\ to \fullsceneGsAR/\fullsceneTsAR, so streaming training benefits both branches.

\paragraph{Cross-branch and skeleton ablations.}
Table~\ref{tab:crossbranch} evaluates encoder sharing, exchange direction, and skeleton injection. All variants share the same object memory and hidden-object policy. We call a difference significant if its paired bootstrap 95\% confidence interval excludes zero (supplementary Sec.~D.5; single training run per variant). Only the full model (\cnumb{8}) ranks among the top two on all four metrics, with the best temporal R and mR. Relative to independent branches without exchange or skeleton injection (\cnum{3}), it significantly raises temporal R/mR, by \gainFullTR/\gainFullTMR\ points, with no significant change in global R/mR, so exchange and skeleton injection together improve interaction recognition while scene-state prediction remains comparable.

With skeleton injection, bidirectional exchange significantly improves global R and mR over independent branches (\cnum{4}; mR by \gainExchGMR\ points), while its temporal gains are not significant. Compared with the full model, $G\!\rightarrow\!T$-only exchange (\cnum{5}) significantly lowers all four metrics and also falls below \cnum{4} on all four, and $T\!\rightarrow\!G$-only exchange (\cnum{6}) significantly lowers global R, so each direction contributes to the full model.

Removing skeleton injection significantly lowers temporal R/mR, by \gainSkelTR/\gainSkelTMR\ points (\cnum{7}), and without it the exchange does not significantly raise temporal R or mR (\cnum{7} vs.\ \cnum{3}). Even without skeleton injection, temporal R@\KTa\ (\ablNoSkelTR\%) remains well above that of MACL$^\dagger$ with actor-centered temporal candidates (\maclActTsAR\%). Finally, a shared encoder is significantly below independent branches in global R/mR and temporal mR, with or without skeleton injection (\cnum{1} vs.\ \cnum{3} and \cnum{2} vs.\ \cnum{4}), supporting separate global and temporal encoders linked by explicit feature exchange.

\section{Conclusion}
\label{sec:conclusion}

We introduced \textbf{In4Graph}, a dual-branch global--temporal framework, and \textsc{Virtual4DSG}, a benchmark with paired global and temporal relation annotations. In4Graph couples branch-specific state and event representations through asymmetric bidirectional exchange over a shared object memory. On \textsc{Virtual4DSG}, it outperforms the adapted baselines in global and temporal recall, with the highest temporal recall at every target-occlusion level and higher global recall than both 3D baselines at intermediate scene states. In ablations, the full model achieves higher global and temporal recall than variants with a shared encoder or one-way exchange.

Our experiments rely on simulator-provided inputs (camera poses, object segments and identities, and visibility-masked actor skeletons) and consider only candidate pairs between geometric neighbors. Simulation enables controlled and reproducible evaluation \cite{yang2025embodiedbench}, but our results remain limited to synthetic data. Future work will therefore integrate learned perception and evaluate the framework on real RGB-D data.

\section*{Acknowledgments}

This research was partly supported by the National Research Council of Science \& Technology (NST) grant by the Korea government (MSIT) (No. GTL25042-000); by the Institute of Information \& Communications Technology Planning \& Evaluation (IITP) grant funded by the Korea government (MSIT) (IITP-2027-RS-2026-25614465, AI Star Fellowship Support Program); by the National Research Foundation of Korea (NRF) grant funded by the Korea government (MSIT) (RS-2026-25510381); and by the ``Advanced GPU Utilization Support Program'' funded by the Government of the Republic of Korea (Ministry of Science and ICT).

\bibliography{references}

\appendix
\setcounter{table}{0}\renewcommand{\thetable}{S\arabic{table}}
\setcounter{figure}{0}\renewcommand{\thefigure}{S\arabic{figure}}
\setcounter{equation}{0}\renewcommand{\theequation}{S\arabic{equation}}

\suppressfloats[t]
\section*{Supplementary Material}

\noindent This supplementary material provides additional \textsc{Virtual4DSG} statistics and generation details (Sec.~\ref{sec:dataset_supp}), additional baseline results (Sec.~\ref{sec:native_task}), error analysis (Sec.~\ref{sec:error_analysis}), and implementation and evaluation details (Sec.~\ref{sec:implementation}), including the hidden-object spatial update policy used for candidate-graph construction (Sec.~\ref{sec:hidden_object_spatial_maintenance}). Its tables, figures, and equations are numbered with the prefix S.

\section{\textsc{Virtual4DSG}: Additional Statistics and Generation Details}
\label{sec:dataset_supp}

\begin{figure*}[t]
\centering
\includegraphics[width=1.0\textwidth]{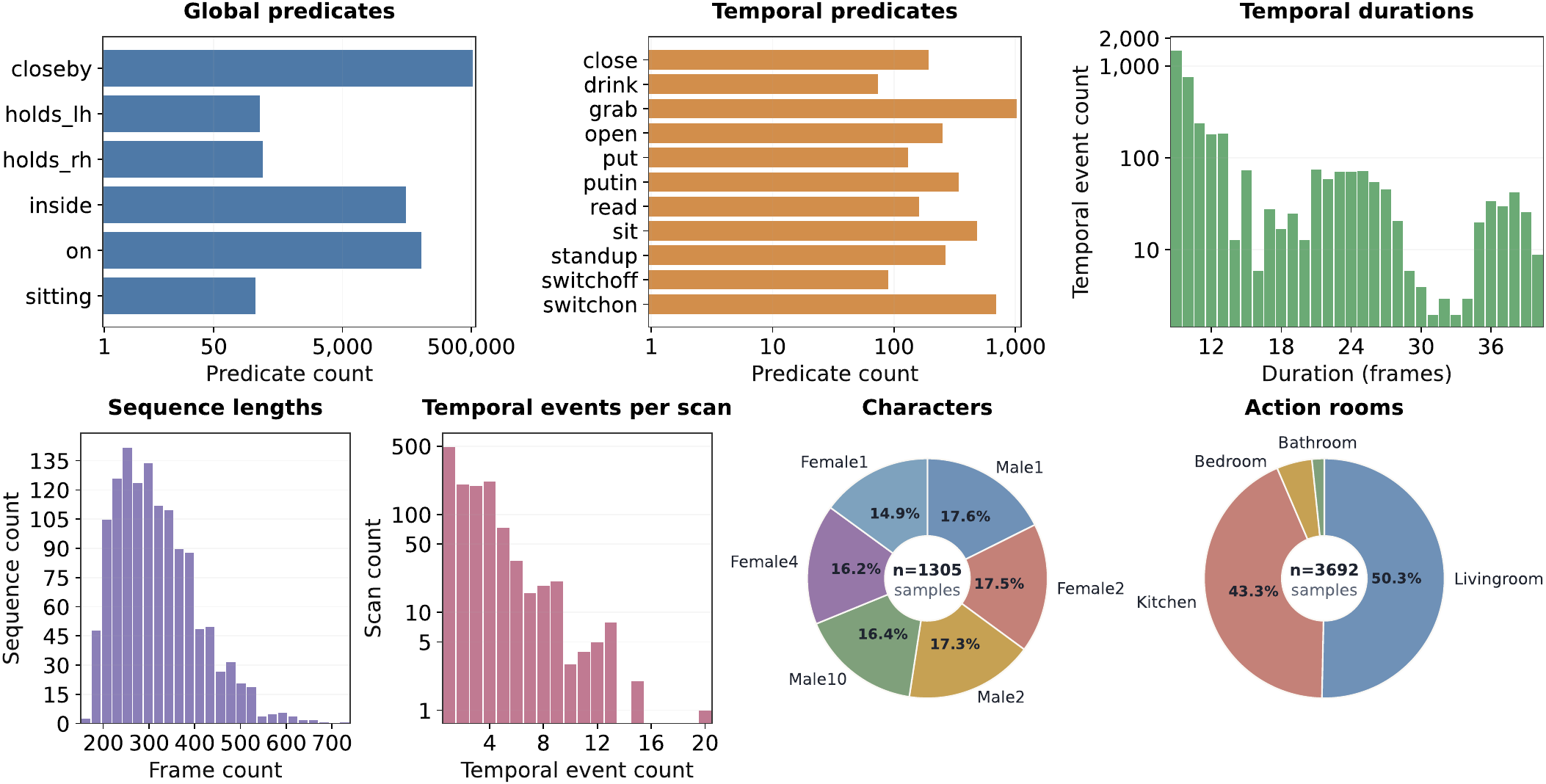}
\caption{Additional statistics of \textsc{Virtual4DSG}. The top row shows the distributions of the \numGlobalPred\ global predicates, \numTemporalPred\ temporal predicates, and temporal-event durations. The bottom row shows sequence lengths, temporal events per sequence (scan), character selection, and action-room composition. Predicate and count distributions use logarithmic axes where indicated.}
\label{fig:combined_dist}
\end{figure*}

\subsection{Predicate distributions}

\paragraph{Predicate vocabulary.}
The global relation vocabulary contains \numGlobalPred\ predicates. Two other VirtualHome relations are not used: \emph{between}, which is defined only for doors connecting rooms and never occurs in the generated sequences, and \emph{facing}, whose simulator-generated labels are not consistent enough to serve as ground truth. Object classes are counted as the \numClasses\ classes that occur in the generated sequences rather than all classes supported by the simulator. Mean recall is computed over predicates with positive GT support in each evaluation split.

Tables~\ref{tab:global_predicate_dist} and \ref{tab:temporal_predicate_dist} report the per-split frequency of each predicate, and Figure~\ref{fig:combined_dist} shows further sequence-level statistics. Both vocabularies are imbalanced, most strongly the global one, in which \emph{holds\_lh} and \emph{holds\_rh} (drawn as \emph{holding} in Figures~\ref{fig:teaser} and~\ref{fig:overview}) are rare because they occur only when the actor ends a sequence holding an object; we therefore report both recall and mean recall.

\begin{table}[t]
\centering
\small
\begin{tabular*}{\columnwidth}{@{\extracolsep{\fill}}lrrrr@{}}
\toprule
\textbf{Global predicate} & \textbf{Count} & \textbf{Train} & \textbf{Val} & \textbf{Test}\\
\midrule
closeby     & \gdClosebyAll & \gdClosebyTr & \gdClosebyVa & \gdClosebyTe \\
holds\_lh   & \gdHoldsLhAll & \gdHoldsLhTr & \gdHoldsLhVa & \gdHoldsLhTe \\
holds\_rh   & \gdHoldsRhAll & \gdHoldsRhTr & \gdHoldsRhVa & \gdHoldsRhTe \\
inside      & \gdInsideAll & \gdInsideTr & \gdInsideVa & \gdInsideTe \\
on          & \gdOnAll & \gdOnTr & \gdOnVa & \gdOnTe \\
sitting     & \gdSittingAll & \gdSittingTr & \gdSittingVa & \gdSittingTe \\
\midrule
\textbf{Total} & \textbf{\gdTotalAll} & \textbf{\gdTotalTr} & \textbf{\gdTotalVa} & \textbf{\gdTotalTe} \\
\bottomrule
\end{tabular*}
\caption{Distribution of the global predicates in the final scene state of each sequence.}
\label{tab:global_predicate_dist}
\end{table}

\begin{table}[t]
\centering
\small
\begin{tabular*}{\columnwidth}{@{\extracolsep{\fill}}lrrrr@{}}
\toprule
\textbf{Temporal predicate} & \textbf{Count} & \textbf{Train} & \textbf{Val} & \textbf{Test} \\
\midrule
close       & \tdCloseAll & \tdCloseTr & \tdCloseVa & \tdCloseTe \\
drink       & \tdDrinkAll & \tdDrinkTr & \tdDrinkVa & \tdDrinkTe \\
grab        & \tdGrabAll & \tdGrabTr & \tdGrabVa & \tdGrabTe \\
open        & \tdOpenAll & \tdOpenTr & \tdOpenVa & \tdOpenTe \\
put         & \tdPutAll & \tdPutTr & \tdPutVa & \tdPutTe \\
putin       & \tdPutinAll & \tdPutinTr & \tdPutinVa & \tdPutinTe \\
read        & \tdReadAll & \tdReadTr & \tdReadVa & \tdReadTe \\
sit         & \tdSitAll & \tdSitTr & \tdSitVa & \tdSitTe \\
standup     & \tdStandupAll & \tdStandupTr & \tdStandupVa & \tdStandupTe \\
switchoff   & \tdSwitchoffAll & \tdSwitchoffTr & \tdSwitchoffVa & \tdSwitchoffTe \\
switchon    & \tdSwitchonAll & \tdSwitchonTr & \tdSwitchonVa & \tdSwitchonTe \\
\midrule
\textbf{Total} & \textbf{\tdTotalAll} & \textbf{\tdTotalTr} & \textbf{\tdTotalVa} & \textbf{\tdTotalTe} \\
\bottomrule
\end{tabular*}
\caption{Distribution of the temporal predicates.}
\label{tab:temporal_predicate_dist}
\end{table}

\subsection{Scene and object statistics}
Table~\ref{tab:scene_stats} summarizes scene-level statistics underlying the \numSeq-sequence, \numScenes-scene benchmark described in Sec.~\ref{sec:dataset}.

\begin{table}[t]
\centering
\small
\begin{tabular*}{\columnwidth}{@{\extracolsep{\fill}}lr@{}}
\toprule
Scenes (train / val / test) & \numScenesTrain\ / \numScenesVal\ / \numScenesTest \\
Sequences (train / val / test) & \numSeqTrain\ / \numSeqVal\ / \numSeqTest \\
Mean sequence length (frames) & \seqLenMean \\
Median sequence length (frames) & \seqLenMedian \\
Object classes & \numClasses \\
Mean object instances per sequence & \numObjPerSeq \\
Temporal events (total / per sequence) & \bothRelationTotal\ / \eventsPerSeq \\
Test temporal units per occlusion level & \occUnitsA\ / \occUnitsB\ / \occUnitsC \\
\bottomrule
\end{tabular*}
\caption{\textsc{Virtual4DSG} scene and object statistics. Splits are scene-disjoint: all sequences rendered from a scene stay in its split. Object instances exclude rooms and characters. Occlusion levels are defined in Sec.~\ref{sec:occlusion_levels}.}
\label{tab:scene_stats}
\end{table}

\subsection{Generation pipeline}

\textsc{Virtual4DSG} is generated from the textual activity programs released with VirtualHome \cite{puig2018virtualhome}. We first apply the provided preprocessing scripts to retain programs that can be converted into executable simulator scripts. For each retained script, we automatically render three sequences using randomly selected characters and scenes. The rendered character is the actor (class label \emph{character}; labeled \emph{human} in Figures~\ref{fig:teaser} and~\ref{fig:overview}). To increase variation within a scene, each rendering uses a newly randomized object arrangement and camera trajectory.

\paragraph{Quality control.}
Every rendered sequence is manually reviewed. We remove sequences shorter than 50 frames, sequences in which camera motion is not synchronized with action execution, sequences containing severe physical implausibility or highly unnatural motion, and sequences exhibiting abnormal actor behavior. The final \numSeq\ sequences are those retained after this review.

\paragraph{Split assignment.}
Scenes are assigned to splits as wholes (\numScenesTrain/\numScenesVal/\numScenesTest\ scenes; \numSeqTrain/\numSeqVal/\numSeqTest\ sequences). The assignment was found by simulated annealing (seed 0) so that the sequences and, for each of the 17 predicates (\numTemporalPred\ temporal and \numGlobalPred\ global), the sequences containing it are divided as close to 65:15:20 as possible, with rarer predicates weighted more heavily. A sequence counts once per predicate however often the predicate occurs, and a global predicate counts when it appears in the sequence's final-state graph; instance and frame counts are not matched. The resulting share of each predicate deviates from the target by at most 1.6 percentage points. Object classes are not balanced: we require only that every class appears in the training split and prefer that classes occurring in at least three scenes also appear in the validation and test splits. All \numClasses\ classes appear in every split except \emph{ceilingfan}, which occurs in a single scene.

\paragraph{Visibility-masked skeletons.}
We project simulator-provided 3D joints into the image plane. A joint is set to zero when its projection lies outside the 2D human mask or the image, or behind the camera; self-occluded joints that project onto the human mask are kept. No additional confidence channel or visibility flag is provided to the model.

\subsection{Occlusion levels}
\label{sec:occlusion_levels}
The occlusion-stratified evaluation (Sec.~\ref{sec:analysis} and Table~\ref{tab:occlusion}) assigns each scan-level temporal GT unit (scan, subject, object, relation) to a level according to its target object. At each scored keyframe, i.e., a keyframe inside the unit's GT interval at which the subject is observed and the target has been observed at least once, the target's occluded fraction is one minus the simulator's total visibility ratio, which treats parts outside the image as not visible. When this ratio is unavailable (e.g., under near-plane clipping), the in-frame occlusion ratio, which ignores out-of-view parts, is used instead; this affects \occFallbackUnits\ of the \occUnitsAll\ test units, \occFallbackAllKf\ of them at every scored keyframe and all \occFallbackAllKf\ in the lowest level. The fractions are averaged over the scored keyframes and binned into $[0,1/3)$, $[1/3,2/3)$, and $[2/3,1]$, yielding \occUnitsA, \occUnitsB, and \occUnitsC\ of the \occUnitsAll\ test units. Because the ratios come directly from the simulator, no manual annotation is involved. Level assignment does not depend on model predictions, and units missed by candidate generation remain in their level's denominator.

\section{Additional Baseline Results}
\label{sec:native_task}

\paragraph{Native candidate graphs.}
The incremental 3D baselines, SGFN \cite{wu2021scenegraphfusion} and MonoSSG \cite{wu2023monossg}, are additionally evaluated using their released GT-preserving candidate-graph construction. In this setting, GT relation edges are retained during graph construction, and the remaining candidates are sampled from neighboring object pairs. Table~\ref{tab:native_graph} reports pair-level triplet performance under this native construction, using the pair-level metric definition of Sec.~\ref{sec:exp_setup}. This is a GT-assisted diagnostic of triplet prediction when annotated pairs are preserved, separate from the proposal-constrained main comparison.

\begin{table}[t]
\centering
\small
\begin{tabular*}{\columnwidth}{@{\extracolsep{\fill}}lcc@{}}
\toprule
\multirow{2}{*}{\textbf{Method}}
& \multicolumn{2}{c}{\textbf{Pair-level R/mR}} \\
\cmidrule(lr){2-3}
& \textbf{@\Kpa} & \textbf{@\Kpb} \\
\midrule
SGFN
& \natSgfnPaR/\natSgfnPaMR
& \natSgfnPbR/\natSgfnPbMR \\
MonoSSG
& \natMonoPaR/\natMonoPaMR
& \natMonoPbR/\natMonoPbMR \\
\bottomrule
\end{tabular*}
\caption{Native-task global relation results for SGFN and MonoSSG using their released GT-preserving candidate-graph construction. The pair-level R/mR metrics follow the pair-level definition of Sec.~\ref{sec:exp_setup} and evaluate complete subject--predicate--object triplets within each directed object pair.}
\label{tab:native_graph}
\end{table}

\paragraph{Score-aggregation control.}
Table~\ref{tab:main_results} reports each baseline with its native score aggregation. Table~\ref{tab:readout} instead applies In4Graph's score aggregation to the 3D baselines, keeping their trained weights and the shared candidate budgets: movement-reset averaging of global relation scores (Eq.~\eqref{eq:movement_reset_average}) and max-based scan-level temporal scoring (Sec.~\ref{sec:pair_prediction}). Score resets use the same estimated dynamicity as In4Graph. This control examines score aggregation within each baseline; it does not make its memory policy or candidate construction identical to In4Graph's. In4Graph's aggregation mainly raises the baselines' global mR@\KGa, from \sgfnGsAMR\ to \sgfnReadGsAMR\ for SGFN and from \monoGsAMR\ to \monoReadGsAMR\ for MonoSSG, whereas their temporal R/mR@\KTa\ remain below 6\%; both baselines stay well below In4Graph, so score aggregation alone does not explain the gap. The mR gain comes almost entirely from the three rare human--object states: with In4Graph's aggregation, SGFN recovers 44 of the 56 \emph{holds\_rh}, 33 of the 49 \emph{holds\_lh}, and 42 of the 44 \emph{sitting} units (up from 32, 20, and 23), and MonoSSG recovers 44, 34, and 38 (up from 38, 24, and 21), whereas recall on \emph{closeby}, \emph{on}, and \emph{inside} changes by at most 0.2 points for both.

\begin{table}[t]
\centering
\small
\setlength{\tabcolsep}{3.5pt}
\begin{tabular*}{\columnwidth}{@{\extracolsep{\fill}}llcc@{}}
\toprule
\textbf{Method} & \textbf{Aggregation}
& \textbf{Global @\KGa} & \textbf{Temporal @\KTa} \\
\midrule
\multirow{2}{*}{SGFN} & Native & \sgfnGsAR/\sgfnGsAMR & \sgfnTsAR/\sgfnTsAMR \\
& In4Graph & \sgfnReadGsAR/\sgfnReadGsAMR & \sgfnReadTsAR/\sgfnReadTsAMR \\
\midrule
\multirow{2}{*}{MonoSSG} & Native & \monoGsAR/\monoGsAMR & \monoTsAR/\monoTsAMR \\
& In4Graph & \monoReadGsAR/\monoReadGsAMR & \monoReadTsAR/\monoReadTsAMR \\
\midrule
In4Graph (ours) & In4Graph & \textbf{\oursGsAR/\oursGsAMR} & \textbf{\oursTsAR/\oursTsAMR} \\
\bottomrule
\end{tabular*}
\caption{Effect of score aggregation on the 3D baselines. \emph{Native} uses each baseline's cumulative averaging, as in Table~\ref{tab:main_results}; \emph{In4Graph} applies movement-reset global averaging and max-based temporal scoring. Global @\KGa\ and Temporal @\KTa\ report scan-level R/mR@\KGa\ and R/mR@\KTa; temporal matches require $\mathrm{tIoU}\geq 0.5$. All values are percentages.}
\label{tab:readout}
\end{table}

\paragraph{Pair recall across occlusion levels.}
The temporal pair recall (TP) of PSG4DFormer \cite{yang2023psg4d} is higher at the more occluded levels (\psgOccATP, \psgOccBTP, and \psgOccCTP; Table~\ref{tab:occlusion}). This trend is consistent with predicate composition rather than robustness to occlusion. \emph{Sit} and \emph{switchon}, mostly with large targets such as sofas and TVs, make up \occSitSwitchonA\ of the \occUnitsA\ least occluded units, whereas \emph{grab} accounts for \occGrabB\ of the \occUnitsB\ units at 33--67\% and \emph{grab} and \emph{putin} for \occGrabPutinC\ of the \occUnitsC\ most occluded units. PSG4DFormer's TP is \psgTPswitchon\ for \emph{switchon} and \psgTPsit\ for \emph{sit} but \psgTPgrab\ for \emph{grab} and \psgTPputin\ for \emph{putin}; weighting these values by each level's composition predicts \psgTPexpA, \psgTPexpB, and \psgTPexpC, close to the observed values, and within \emph{grab} TP decreases with occlusion (\psgGrabTPA, \psgGrabTPB, and \psgGrabTPC).

\paragraph{MACL training setting.}
MACL \cite{nguyen2025motion}, marked $^\dagger$ in Table~\ref{tab:main_results}, is trained on full sequences rather than the first 32 frames of the released default, padded to the longest scan (736 frames), using 1{,}000 Sinkhorn iterations and $\tau=0.05$. As in the authors' public implementation, motion strength is not computed (it requires optical flow), so shuffle-based negatives are inactive and training uses the relation and triplet-based contrastive losses. To fit full sequences in memory, the optimal-transport distance uses a single transport mass instead of scanning all masses (Algorithm~1 of the original paper); a unit test confirms that distances and gradients match the reference computation on the tested inputs.

\paragraph{Candidate selection of the 4D baselines.}
Under our joint-task adaptation, MACL ranks candidate pairs with one proposal score shared by both relation types, and its temporal predictions use the \budgetT\ top-ranked pairs of each scan. Across the test scans, \maclGlobalOnly\% of these retained pairs have global but no temporal GT relations, and only \maclOrigKept\ of the \maclDiagPairs\ unique GT temporal pairs are retained. Keeping the same checkpoint scores and per-scan budget but restricting selection to pairs whose subject is the actor, as in In4Graph's actor-centered temporal candidates, retains \maclActorKept\ of the \maclDiagPairs\ pairs. The shared ranking thus allocates MACL's temporal budget mostly to pairs without temporal relations, which accounts for its low temporal pair recall (\maclTP\% in Table~\ref{tab:main_results}). These counts are pooled over scans, whereas TP averages over scans.

Table~\ref{tab:actor_restricted} re-evaluates both 4D baselines under this actor restriction. The checkpoints and the budget $N_T=\budgetT$ are those of Table~\ref{tab:main_results}; only the temporal pair selection at inference changes, and the models are not retrained. Object classification, GP, and global scan-level recall are identical to the original runs for both methods, and global pair-level recall differs by at most 0.003 points. Temporal pair recall rises to \maclActTP\% for MACL and \psgActTP\% for PSG4DFormer, close to In4Graph's \oursTP\%; in pooled counts, PSG4DFormer's retained pairs rise from \psgOrigKept\ to \psgActorKept\ of the \maclDiagPairs, and In4Graph retains \oursKept. Scan-level R@\KTa\ rises from \maclTsAR\ to \maclActTsAR\ for MACL and from \psgTsAR\ to \psgActTsAR\ for PSG4DFormer. Actor-centered candidate selection thus removes a large part of MACL's temporal deficit under our adaptation and a smaller part of PSG4DFormer's, which supports selecting temporal candidates separately, as In4Graph does. At near-equal pair coverage, however, both baselines remain well below In4Graph on every triplet metric (e.g., pair-level R@\Kpa\ of \maclActTpaR\ and \psgActTpaR\ versus \oursTpaR), so In4Graph's advantage is not explained by its actor-centered candidates alone.

\begin{table}[t]
\centering
\small
\setlength{\tabcolsep}{3pt}
\begin{tabular*}{\columnwidth}{@{\extracolsep{\fill}}lccccc@{}}
\toprule
& \multicolumn{2}{c}{\textbf{MACL}} & \multicolumn{2}{c}{\textbf{PSG4DFormer}} & \\
\cmidrule(lr){2-3}\cmidrule(lr){4-5}
\textbf{Metric} & Native & Actor & Native & Actor & \textbf{In4Graph} \\
\midrule
TP & \maclTP & \maclActTP & \psgTP & \psgActTP & \textbf{\oursTP} \\
\midrule
Pair-level R@\Kpa & \maclTpaR & \maclActTpaR & \psgTpaR & \psgActTpaR & \textbf{\oursTpaR} \\
Pair-level mR@\Kpa & \maclTpaMR & \maclActTpaMR & \psgTpaMR & \psgActTpaMR & \textbf{\oursTpaMR} \\
Pair-level R@\Kpb & \maclTpbR & \maclActTpbR & \psgTpbR & \psgActTpbR & \textbf{\oursTpbR} \\
Pair-level mR@\Kpb & \maclTpbMR & \maclActTpbMR & \psgTpbMR & \psgActTpbMR & \textbf{\oursTpbMR} \\
\midrule
Scan-level R@\KTa & \maclTsAR & \maclActTsAR & \psgTsAR & \psgActTsAR & \textbf{\oursTsAR} \\
Scan-level mR@\KTa & \maclTsAMR & \maclActTsAMR & \psgTsAMR & \psgActTsAMR & \textbf{\oursTsAMR} \\
Scan-level R@\KTb & \maclTsBR & \maclActTsBR & \psgTsBR & \psgActTsBR & \textbf{\oursTsBR} \\
Scan-level mR@\KTb & \maclTsBMR & \maclActTsBMR & \psgTsBMR & \psgActTsBMR & \textbf{\oursTsBMR} \\
\bottomrule
\end{tabular*}
\caption{Temporal results of the 4D baselines on the test split with native and actor-restricted temporal pair selection. \emph{Native} repeats Table~\ref{tab:main_results}; \emph{Actor} selects temporal pairs only among pairs whose subject is the actor, with the same checkpoints and budget $N_T=\budgetT$ and without retraining. TP is temporal pair recall, and temporal matches require $\mathrm{tIoU}\geq 0.5$. All values are percentages.}
\label{tab:actor_restricted}
\end{table}

\section{Error Analysis}
\label{sec:error_analysis}

\paragraph{Protocol.}
We decompose the missed GT units on the \numSeqTest\ test scans using the same predictions as the main evaluation. Each missed unit is assigned to the first failing stage: \emph{pair proposal} if its directed pair is not retained by the pair selector; \emph{object classification} if either endpoint class is wrong; \emph{relation readout} if the GT relation is not among the pair's top-$n$ relations, where $n$ is the pair's number of GT relations of that scope (global or temporal); and, for temporal units, \emph{temporal support} if the predicted interval fails the tIoU threshold. Unlike scan-level R@K, this criterion applies no cutoff $K$ across the scan, and the stages indicate where an error is detected rather than its underlying cause. The top-$n$ test is slightly more lenient than pair-level R@\Kpa, since a GT relation within the top $n$ counts even when a non-GT relation ranks above it.

\begin{table}[t]
\centering
\small
\setlength{\tabcolsep}{5.0pt}
\begin{tabular*}{\columnwidth}{@{\extracolsep{\fill}}lrrr@{}}
\toprule
\textbf{Error source} & \textbf{Count} & \textbf{Share (\%)} &
\textbf{Global / Temporal} \\
\midrule
Pair proposal         & \errPairN & \errPairPct & \errPairG\ / \errPairT \\
Object classification & \errObjN  & \errObjPct  & \errObjG\ / \errObjT \\
Relation readout      & \errReadN & \errReadPct & \errReadG\ / \errReadT \\
Temporal support      & \errSpanN & \errSpanPct & \errSpanG\ / \errSpanT \\
\bottomrule
\end{tabular*}
\caption{Decomposition of missed GT units by the first failing stage, in the order checked. Shares are computed over the missed units; the last column gives global/temporal counts. Object classification errors are counted on top-1 classes, so pair-level R@K with $K>1$ can still recover some of these units.}
\label{tab:error_decomposition}
\end{table}

Of the \errGTAll\ GT units (\errGTG\ global and \errGTT\ temporal), \errAll\ (\errRate\%) are missed. Object classification is the dominant source (\errObjPct\%), followed by pair proposal (\errPairPct\%) and relation readout (\errReadPct\%). Because global annotations greatly outnumber temporal annotations, the aggregate counts are dominated by global units. Among the \errAllT\ missed temporal units, however, \errSpanT\ have the correct relation but an inaccurate interval, making temporal support the main remaining source of temporal errors.

\paragraph{Dominant patterns.}
Because a misclassified node invalidates every unit it participates in, the \errObjN\ object-classification units stem from only \errObjNodes\ misclassified object nodes; the most frequent confusions are \emph{\errObjModeA} (\errObjModeAN\ units) and \emph{\errObjModeB} (\errObjModeBN). Global readout errors mostly read \emph{closeby} as \emph{on} (\errReadModeAN) or \emph{inside} (\errReadModeBN), and \errTempPutN\ of the \errReadT\ temporal readout errors confuse \emph{put} and \emph{putin}.

\section{Implementation and Evaluation Details}
\label{sec:implementation}

\subsection{Hyperparameters}
Table~\ref{tab:hyperparams} lists the principal training and evaluation hyperparameters used in our experiments. $N_G$ and $N_T$ (candidate-pair budgets; Sec.~\ref{sec:pair_prediction}), the recall cutoffs, and the $\mathrm{tIoU}$ threshold (Sec.~\ref{sec:exp_setup}) are repeated here for completeness.

\begin{table}[t]
\centering
\small
\begin{tabular*}{\columnwidth}{@{\extracolsep{\fill}}ll@{}}
\toprule
\textbf{Hyperparameter} & \textbf{Value} \\
\midrule
Global candidate budget $N_G$ & \budgetG \\
Temporal candidate budget $N_T$ & \budgetT \\
Pair-level recall cutoffs & \Kpa, \Kpb \\
Global scan-level recall cutoffs & \KGa, \KGb \\
Temporal scan-level recall cutoffs & \KTa, \KTb \\
Geometric receptive radius $r_{\mathrm{rec}}$ & \rRec\ m \\
Temporal span threshold (tIoU) & 0.5 \\
Optimizer & AdamW (AMSGrad) \\
Learning rate; temporal-branch multiplier & $1\times10^{-4}$; 0.25 \\
Scheduler & ReduceLROnPlateau \\
Precision; gradient clipping & FP32; none \\
Effective batch size & \effBatch \\
Early-stopping patience & \esPatience\ epochs \\
$\lambda_{\mathrm{node}}$, $\lambda_{\mathrm{gr}}$, $\lambda_{\mathrm{gp}}$ & 0.2, 1.0, 0.3 \\
$\lambda_{\mathrm{tr}}$, $\lambda_{\mathrm{tp}}$, $\lambda_{\mathrm{span}}$, $\lambda_{\mathrm{skel}}$ & 1.5, 0.5, 0.2, 0.15 \\
Initial exchange gates $\alpha$ (per channel) & 0.1 \\
Skeleton encoder look-back $L$ & \skelRF\ frames \\
Training drop rate of non-GT edges & \edgeDropRate \\
Training global candidate cap & \trainCapG \\
Actor-cue threshold ($\theta_{\mathrm{on}}=\theta_{\mathrm{off}}$) & \dynActOn \\
Actor-cue EMA factor $\beta$ & \dynActAlpha\ (no smoothing) \\
Object-cue threshold & \dynObjThr \\
Hand-proximity distance $d_{\mathrm{hand}}$ & 0.3 m \\
Empty judgments for release $k_{\mathrm{empty}}$ & 2 \\
Free-space test$^{*}$: $\epsilon_{\mathrm{occ}}$, window, $n_{\min}$, $\rho$ & 0.02 m, 3 px, 4, 0.4 \\
Bootstrap resamples & \bootB \\
\bottomrule
\end{tabular*}
\caption{Hyperparameters used for the main In4Graph configuration. $^{*}$The free-space test values are shared with the seen-through check used when accumulating per-frame point clouds.}
\label{tab:hyperparams}
\end{table}

\paragraph{Selection procedure.}
The global budget $N_G=\budgetG$ and the scan-level recall cutoffs were chosen from the GT statistics of the validation and test splits and are at or above the mean number of GT triplets per test scan, \gtPerScanG\ global and \gtPerScanT\ temporal; recall can still be limited by pair selection and scan-level ranking and, in scans with more GT units than $K$, by the cutoff itself. For the temporal cutoffs, \scansOverKTa\ and \scansOverKTb\ of the \numSeqTest\ test scans contain more than \KTa\ and \KTb\ temporal GT units, respectively, so temporal scan-level R@\KTa\ and R@\KTb\ are at most \ceilTa\% and \ceilTb\% for any method; pair-level recall, which ranks within each pair, is not bounded in this way. For the global cutoffs, \scansOverKGa\ of the \numSeqTest\ test scans contain more than \KGa\ global GT units and none more than \KGb, so global scan-level R@\KGa\ is at most \ceilGa\% and R@\KGb\ is not limited by the cutoff. The pair budget $N_G=\budgetG$ is exceeded by the GT pairs of \scansOverNG\ scans, which limits pooled global pair recall to \ceilGP\% (GP is averaged over scans). With $r_{\mathrm{rec}}=\rRec$ m, a frame with temporal candidates contains \tNodesMean\ temporal nodes on average, including the actor, and only \tNodesOverPct\% of such frames, none in the test split, have more than \budgetT\ actor--object candidate pairs, so the frame-wise temporal budget $N_T=\budgetT$ rarely limits the candidate pairs. The learning rate follows the 3D backbone configuration. Validation is run after every epoch. Every method, including the baselines, is evaluated at the checkpoint with the highest validation relation IoU between predicted and GT relations, averaged over global and temporal relation classes, and training stops when this IoU has not improved for \esPatience\ epochs; the 3D baselines are validated on scan graphs without frames, so their temporal relations are counted once per scan. The skeleton look-back is inherited from the skeleton backbone.

\subsection{Training and inference procedure}
In4Graph is trained with the joint objective of Sec.~\ref{sec:learning_inference}; both branches are optimized together from initialization, without staged training, curriculum, or branch-wise pretraining. Node classification, temporal relation prediction, and SkelHead use cross entropy; global relations and both pair heads use binary cross entropy. The dynamicity estimator (Sec.~\ref{sec:dynamicity}) is trained separately and kept fixed. The actor identity provided with the skeleton is used to construct the temporal initial graph and is not an input to ObjHead.

A frame is kept as a keyframe when the camera has moved more than 0.3\,m or rotated more than 5$^\circ$ since the last keyframe, or when any actor joint is visible, even with a static camera; the first frame is always kept. The rule does not use GT event intervals, so the presence of a frame does not reveal when an event occurs. On the test split, \kfPct\% of the frames (\numKfTest\ of \numFramesTest) are keyframes, and the same keyframes are used for all methods; apart from this selection, the baselines do not take the skeleton as input. The time index $t$ counts the original frames: Temporal MP, the Pair TCN, and the skeleton look-back $L$ operate on this index, frames that are not keyframes are absent for the graph branches, and the skeleton encoder also receives their masked skeletons.

Temporal MP applies two causal convolution layers (kernel 3) with a residual connection, separately to node and edge sequences, with absent frames zero-filled; each node is then fused with the mean of its refined incident edge features. Temporal PairHead combines each temporal pair $(c,j)$ with the actor context. With $u_{cj,t}=W_s h^T_{c,t}+W_o h^T_{j,t}$, $\eta_t=W_c h^T_{c,t}$, and $a_{cj,t}=W_e\tilde e^T_{cj,t}$ (notation of Sec.~\ref{sec:feature_exchange}), it forms
\begin{equation}
    z_{cj,t}=[u_{cj,t};\eta_t;a_{cj,t};u_{cj,t}\odot\eta_t;u_{cj,t}-\eta_t],
\end{equation}
and refines the pair feature as
\begin{equation}
    f_{cj,t}=u_{cj,t}+\sigma(\operatorname{MLP}_{g}(z_{cj,t}))\odot\eta_t+\operatorname{MLP}_{p}(z_{cj,t}),
\end{equation}
where the gate controls how much actor context enters the pair feature and the second MLP contributes an unrestricted residual correction. A dilated causal temporal convolution with four blocks (dilations 1, 2, 4, and 8) processes $f_{cj,1:t}$; with output $\tilde f_{cj,t}$, the pair probability is $s^T_{cj,t}=\sigma(w_T^\top\tilde f_{cj,t}+b_T)$, and Temporal RelHead operates on the same representation. The output at frame $t$ accumulates all per-frame predictions (rows) up to $t$, including identities outside the current graph; each object's class is the argmax of its ObjHead probabilities averaged over these rows, without movement reset, and is shared by global and temporal triplets.

Each training sample is a complete scan processed in a single causal forward pass: the global branch at frame $t$ uses observations up to $t$, Temporal MP is a causal temporal convolution, the skeleton encoder sees frames $t-L$ to $t$, $T\!\rightarrow\!G$ injection uses each object's latest temporal state at or before $t$, and dynamicity and hidden-object updates (Secs.~\ref{sec:dynamicity} and \ref{sec:hidden_object_spatial_maintenance}) use only observations up to $t$. The prediction at frame $t$ therefore equals that of the model run on the prefix ending at $t$, so training matches streaming inference without replaying prefixes. Training and inference differ in candidate selection: training randomly drops candidate edges without a GT relation with probability \edgeDropRate, always keeping GT edges, and keeps at most \trainCapG\ global and $N_T=\budgetT$ temporal candidate pairs per frame, whereas inference applies Top-$N$ selection.

Temporal targets are frame-wise: a candidate takes the annotated predicate at frames inside a GT interval and ``none'' elsewhere. The soft temporal-IoU loss (Eq.~\eqref{eq:soft_tiou_loss}) sums only over the training rows in which the pair of the key is a temporal candidate, including the randomly retained rows outside the GT interval; frames without such a row contribute to neither the numerator nor the denominator. The loss is averaged over the keys that have at least one such row inside their GT interval, with $\epsilon=10^{-6}$. Global targets are final-state labels for frame-wise global rows built from the causal prefix. A node row is supervised with its final class at every frame, since the class does not change with motion. A pair row receives its final-state relations only from the last estimated movement of either endpoint onward (frame $\geq \max$ of the two endpoints' last movements), from which point the pair's relations are assumed to have reached their final state; earlier rows receive no global pair or relation loss. Movements are taken from the estimated dynamicity cue, not from GT, and the rows are assigned offline over the whole scan; this assignment affects only the losses, not the causal forward pass. This supervision uses the same post-movement window as the evaluation-time score aggregation (Eq.~\eqref{eq:movement_reset_average}), and when a pair has several supervised rows they share a unit loss weight. All loss terms use the fixed weights in Table~\ref{tab:hyperparams}.

\paragraph{Full-scene training variant.}
The full-scene variant in Sec.~\ref{sec:analysis} trains the global branch as the 3D baselines are trained: on each scan's final accumulated scene, processed once per scan, with final-state targets on its neighbor pairs and global class weights counted on that scene. The temporal branch keeps its causal keyframe graphs and skeleton input, but during training its global-to-temporal injection receives global features computed from the whole scan. Evaluation is streaming and causal, as for the main model.

\subsection{Dynamicity estimation}
\label{sec:dynamicity}
The dynamicity $d_{i,t}$ (Sec.~\ref{sec:geometric_graph}) is estimated online from observations up to frame $t$ by two gradient-boosted tree classifiers, one for the actor and one for objects, implemented with the HistGradientBoostingClassifier of scikit-learn \cite{pedregosa2011scikit} (400 iterations). Only the actor cue gates temporal candidate construction; both cues reset global relation scores (Eq.~\eqref{eq:movement_reset_average}), and the object cue also determines hidden-object attachment (Sec.~\ref{sec:hidden_object_spatial_maintenance}). At inference, the estimator uses no GT predicate labels or event intervals; supervision and calibration are described below.

\paragraph{Actor cue.}
The actor classifier uses 140 motion and posture features computed from the joints retained by the visibility mask, per joint group over windows of 4 to 32 frames. Its probability is binarized with on and off thresholds after optional exponential-moving-average smoothing; at the selected values ($\beta=\dynActAlpha$, $\theta_{\mathrm{on}}=\theta_{\mathrm{off}}=\dynActOn$), this is a single per-frame threshold.

\paragraph{Object cue.}
Each object's classifier uses 26 features: an oriented-bounding-box change score relative to the object's last valid observation, and proximity features to the actor, including the gap between their axis-aligned boxes, the center distance, adjacency (gap within \dynAdjGap\,m), and how often they were adjacent in recent frames. Its probability is thresholded at \dynObjThr.

\paragraph{Training.}
Both classifiers are trained on per-frame simulator labels (actor motion; object manipulation or carrying) from the training and validation splits. Thresholds are selected on out-of-fold probabilities from scene-level five-fold cross-validation: for the actor, the operating point $(\beta,\theta_{\mathrm{on}},\theta_{\mathrm{off}})$ with $\theta_{\mathrm{off}}\leq\theta_{\mathrm{on}}$ that has the lowest false-positive rate on idle frames among those with at least 97\% recall on interaction frames, and for objects, the threshold that maximizes F1. Test sequences are never used for training or selection, and simulator labels are not used at inference. Because the final classifiers are fit on both splits, the cue on validation scans, used for checkpoint selection, is in-sample. On the test split, the actor cue reaches a precision, recall, and F1 of \dynActP, \dynActR, and \dynActF, and the object cue reaches \dynObjP, \dynObjR, and \dynObjF. Replacing both cues with simulator labels at test time changes global R@\KGa\ and temporal R@\KTa\ from \oursGsAR/\oursTsAR\ to \oracleGsAR/\oracleTsAR.

\begin{table*}[t]
\centering
\small
\begin{tabular*}{\textwidth}{@{\extracolsep{\fill}}lcccc@{}}
\toprule
\textbf{Comparison (A $-$ B)} & \textbf{Global R@\KGa} & \textbf{Global mR@\KGa} & \textbf{Temporal R@\KTa} & \textbf{Temporal mR@\KTa} \\
\midrule
\multicolumn{5}{@{}l}{\textit{Full model vs.\ independent branches}} \\
\cnumb{8} $-$ \cnum{3} (exchange $+$ skel.\ vs.\ neither) & $-$0.2 [$-$0.4, 0.0] & 1.1 [$-$0.6, 2.9] & \textbf{8.0 [5.4, 10.9]} & \textbf{10.3 [5.6, 14.8]} \\
\midrule
\multicolumn{5}{@{}l}{\textit{Exchange, with skel.}} \\
\cnumb{8} $-$ \cnum{4} (both vs.\ none) & \textbf{0.3 [0.1, 0.6]} & \textbf{2.2 [0.5, 4.0]} & 2.1 [$-$0.1, 4.6] & 2.9 [$-$0.9, 6.7] \\
\cnum{5} $-$ \cnum{4} ($G\!\rightarrow\!T$ vs.\ none) & \textbf{$-$3.3 [$-$3.7, $-$3.0]} & \textbf{$-$5.1 [$-$7.5, $-$3.0]} & $-$2.1 [$-$4.8, 0.5] & $-$2.0 [$-$6.4, 2.3] \\
\cnum{6} $-$ \cnum{4} ($T\!\rightarrow\!G$ vs.\ none) & \textbf{$-$0.8 [$-$1.1, $-$0.6]} & 1.0 [$-$0.9, 2.9] & 1.1 [$-$1.1, 3.2] & 2.7 [$-$1.4, 6.6] \\
\cnumb{8} $-$ \cnum{5} (both vs.\ $G\!\rightarrow\!T$) & \textbf{3.7 [3.3, 4.1]} & \textbf{7.2 [4.9, 9.8]} & \textbf{4.3 [1.6, 7.2]} & \textbf{4.9 [1.2, 9.0]} \\
\cnumb{8} $-$ \cnum{6} (both vs.\ $T\!\rightarrow\!G$) & \textbf{1.2 [0.9, 1.5]} & 1.2 [$-$0.3, 2.8] & 1.1 [$-$0.9, 3.1] & 0.2 [$-$3.9, 4.2] \\
\midrule
\multicolumn{5}{@{}l}{\textit{Exchange, without skel.}} \\
\cnum{7} $-$ \cnum{3} (both vs.\ none) & \textbf{$-$1.1 [$-$1.5, $-$0.8]} & 1.2 [$-$0.1, 2.9] & 1.2 [$-$1.2, 3.8] & 0.4 [$-$3.7, 5.0] \\
\midrule
\multicolumn{5}{@{}l}{\textit{Skeleton injection}} \\
\cnumb{8} $-$ \cnum{7} (with exchange) & \textbf{0.9 [0.7, 1.2]} & $-$0.1 [$-$1.5, 1.0] & \textbf{6.8 [4.3, 9.6]} & \textbf{9.8 [5.0, 14.4]} \\
\cnum{4} $-$ \cnum{3} (without exchange) & \textbf{$-$0.5 [$-$0.8, $-$0.3]} & $-$1.0 [$-$2.6, 0.4] & \textbf{5.9 [3.1, 8.7]} & \textbf{7.4 [2.4, 12.4]} \\
\midrule
\multicolumn{5}{@{}l}{\textit{Shared encoder}} \\
\cnum{1} $-$ \cnum{3} (without skel.) & \textbf{$-$5.1 [$-$5.5, $-$4.7]} & \textbf{$-$4.9 [$-$6.8, $-$3.3]} & $-$1.1 [$-$3.8, 1.6] & \textbf{$-$5.7 [$-$10.2, $-$0.9]} \\
\cnum{2} $-$ \cnum{4} (with skel.) & \textbf{$-$3.2 [$-$3.5, $-$2.9]} & \textbf{$-$2.6 [$-$4.8, $-$0.4]} & $-$2.4 [$-$4.9, 0.1] & \textbf{$-$5.4 [$-$9.9, $-$1.0]} \\
\bottomrule
\end{tabular*}
\caption{Paired bootstrap 95\% confidence intervals for the ablation comparisons of Table~\ref{tab:crossbranch}. Each cell gives the difference A $-$ B in percentage points and its interval. Differences are computed from unrounded values, so some differ by 0.1 from the difference of the rounded entries in Table~\ref{tab:crossbranch}. Bold marks intervals that exclude zero.}
\label{tab:ablation_ci}
\end{table*}

\subsection{Hidden-object spatial-state maintenance}
\label{sec:hidden_object_spatial_maintenance}
The persistent cached neighbors (Sec.~\ref{sec:geometric_graph}) rely on an identity-linked object memory and the rule-based hidden-object spatial update policy, which maintains the spatial state of previously observed but currently unobserved objects. Retaining the last observed state of an unobserved object is shared with the 3D baselines (Sec.~\ref{sec:eval_details}); attachment, propagation, and release are specific to In4Graph and are not applied to any baseline.

\paragraph{Observation and non-observation states.}
The policy has four states. Visible objects are \texttt{OBSERVED} and update the memory; a re-observed object returns to this state immediately. An object that becomes unobserved is \texttt{ATTACHED} to the nearer visible hand joint if, at its last observation, it was dynamic (Sec.~\ref{sec:dynamicity}) and within $d_{\mathrm{hand}}$ of that joint; otherwise it is \texttt{STATIC\_CACHED} and keeps its last observed spatial state. These are memory-management states, not predicted relation classes, and the same policy and estimated cues are used in training and evaluation.

\paragraph{Propagation and evidence-based release.}
An \texttt{ATTACHED} object is translated by the displacement of its hand joint, or of the same arm's elbow if the hand is not visible, keeping its box size and orientation; if neither is visible, it stays in place. Release requires free-space evidence, tested in frames where the attached hand is visible: the object's last observed points are moved with the hand and projected into the current depth map, and the location is judged empty when enough non-occluded points ($\geq n_{\min}$ and a fraction $\geq\rho$) are seen through, i.e., the observed depth lies more than $\epsilon_{\mathrm{occ}}$ behind them. After $k_{\mathrm{empty}}$ consecutive empty judgments, the object becomes \texttt{ESTIMATED} and is fixed at its position before release. Non-observation alone does not establish release.

\paragraph{Actor nodes.}
The actor is treated as unobserved at a keyframe when it lacks a valid 3D observation (a filtered 2D box, at least four 3D points, and a valid oriented bounding box). If some joints still pass the visibility mask, its cached box is translated by the displacement of the hips joint since that joint was last seen if it is visible, and otherwise by the mean displacement of the visible joints with a previous position, and is enlarged to contain all visible joints; with no visible joint, the actor becomes \texttt{STATIC\_CACHED}. Because joint visibility is computed from the actor's segmentation, the first case occurs at only one of the \numKfTest\ test keyframes, whereas the actor is \texttt{STATIC\_CACHED} at \actorStaticPct\% of them. Actors are never attached. Propagated geometry is an estimate from available cues, not a new observation.

\paragraph{Use in graph construction.}
The maintained estimates determine the expanded boxes used for neighbor construction (Eq.~\eqref{eq:aabb_graph}). Visible objects anchor the global initial graph and the actor anchors the temporal initial graph when it is visible and estimated to be moving; unobserved objects can enter as neighbors under the same geometric and pair-selection rules, so retaining an identity in memory does not guarantee its inclusion in either graph.

\subsection{Evaluation details}
\label{sec:eval_details}
\paragraph{Baseline adaptation: training.}
The 3D baselines are trained on one static scene per scan, whose point cloud is accumulated up to the end of the scan, with each object at its final pose. Its global labels are the final-state relations between the original identities. To expose them to temporal relations, we add to each training and validation scene, for every event, a separate copy of the actor, and of the target object if it is movable, taken from one frame of the event interval. The frame is drawn with a fixed seed from the frames of the interval in which the actor is visible, excluding 40\% (at least three frames) at each end; if no frame remains, the middle visible frame is used, and if the actor is never visible, the same rule is applied to the whole interval. Each copy receives an event-specific instance ID and the class of its original entity. Its only relation label is the event's temporal relation, supervised as an edge between the actor copy and the target (or its copy), so pairs that involve a copy have no global relation. No edges are formed between copies from different events or between copies of the same entity. Copy IDs are mapped back to the original identities for evaluation. Test scans use the unmodified sequential data and contain no copies. For the 4D baselines, each final-state relation is expanded into frame-level supervision: relations unaffected by an interaction span the full sequence, whereas a relation produced by an interaction begins at the end of that interaction and continues to the final frame.

\paragraph{Baseline adaptation: inference.}
At inference, the 3D baselines average final global node and edge probabilities over all observations, and a global relation score is the mean over the frames in which its pair is observed; for temporal output, each pair's relation probabilities are cumulatively averaged through the current frame, and the argmax over temporal predicates plus ``none'' defines the activity mask. The 4D baselines predict offline from the whole sequence. As in their native design, frame-wise relation logits are max-pooled over time inside the model, and the resulting sigmoid probabilities rank relations and triplets; frames with a positive span logit (sigmoid probability above 0.5) form the predicted activity mask used for tIoU and mAP. Global relations are scored without the predicted spans. Multiple spans for the same pair--predicate are unioned, and duplicate candidate scores retain their maximum. PSG4DFormer's pair score is used for proposal ranking and its relation score for triplet ranking, matching In4Graph's two-stage evaluation. For every method, the object-class probabilities used in pair-level ranking are the outputs of its own classifier averaged over frames; no method uses GT classes.

\paragraph{Baseline adaptation: unobserved objects.}
At test time, both 3D baselines run with persistent hidden nodes: an object that becomes unobserved keeps its last observed bounding box, points, descriptor, and image view, and remains a graph node while its box overlaps that of a visible object; neighbors are recomputed from box overlaps at every frame. This matches In4Graph's retention of unobserved objects without motion cues, but In4Graph's attachment and propagation, temporal candidate construction, and movement-reset score aggregation are not applied to the baselines, except for the aggregation in Table~\ref{tab:readout}.

\paragraph{Pair recall.}
GP counts final-state global pairs whose endpoints are both observed during the scan, which holds for every final-state pair in the test split. At the intermediate checkpoints of Sec.~\ref{sec:analysis}, global recall likewise counts only GT relations whose endpoints have been observed by the checkpoint. A GT temporal pair is covered by TP only if it is among the scan's \budgetT\ retained temporal pairs and was selected at one or more valid keyframes of its activity: keyframes inside the GT interval at which the subject is observed and the object has been observed. Table~\ref{tab:main_results} averages both over test scans.

\paragraph{Interval quality.}
Mean tIoU is averaged over matched GT temporal units, where a unit merges the annotated intervals that share a key: the subject, the object, the classes of both, and the predicate. This merging reduces the \tdTotalTe\ test events of Table~\ref{tab:temporal_predicate_dist} to \errGTT\ units. The same units are used for recall, mAP, and occlusion levels, and tIoU is computed over keyframes. A unit is matched when a prediction has the same key and a non-empty predicted interval; a matched prediction that does not overlap the unit contributes a tIoU of 0. Because the average is defined only over matched units, Table~\ref{tab:interval_quality} also reports the fraction of GT units that are matched.

\paragraph{Temporal mAP.}
Every temporal candidate in a scan is treated as a detection and ranked by the relation score used for triplet ranking (Sec.~\ref{sec:exp_setup}). A detection is a true positive when a GT unit with the same key exists in the same scan, the predicted interval is non-empty, and the tIoU between the predicted and GT activity masks is at least the evaluated threshold (0.3, 0.5, or 0.7). For each predicate, detections from all test scans are ranked together, and AP is the area under the precision--recall curve with ActivityNet-style interpolation \cite{caba2015activitynet}, which replaces the precision at each recall level by the maximum precision at any higher recall. mAP averages AP over all predicates with GT in the test split, with no predicate excluded. All methods are evaluated with the same implementation. Table~\ref{tab:interval_quality} compares In4Graph with PSG4DFormer, the strongest temporal baseline in Table~\ref{tab:main_results}.

\begin{table}[t]
\centering
\small
\setlength{\tabcolsep}{3.5pt}
\begin{tabular*}{\columnwidth}{@{\extracolsep{\fill}}lccccc@{}}
\toprule
& & & \multicolumn{3}{c}{\textbf{mAP at tIoU}} \\
\cmidrule(l){4-6}
\textbf{Method} & \textbf{Matched} & \textbf{Mean tIoU} & 0.3 & 0.5 & 0.7 \\
\midrule
PSG4DFormer & \psgMatchCov & \psgMeanTIoU & \psgMAPa & \psgMAPb & \psgMAPc \\
In4Graph (ours) & \textbf{\oursMatchCov} & \textbf{\oursMeanTIoU} & \textbf{\oursMAPa} & \textbf{\oursMAPb} & \textbf{\oursMAPc} \\
\bottomrule
\end{tabular*}
\caption{Interval quality of temporal predictions on the test split. \emph{Matched} is the fraction of GT temporal units that are matched. All values are percentages.}
\label{tab:interval_quality}
\end{table}

\paragraph{Bootstrap confidence intervals.}
The \numSeqTest\ test scans are resampled with replacement \bootB\ times (random seed 0), and each metric is recomputed on every resample; the 95\% interval is given by the 2.5th and 97.5th percentiles. For a difference between two models, both are evaluated on the same resamples and the interval is computed from the per-resample difference.

\paragraph{Ablation confidence intervals.}
Table~\ref{tab:ablation_ci} lists the paired 95\% CIs for the comparisons in the cross-branch and skeleton ablations (Table~\ref{tab:crossbranch}). Row numbers refer to that table. In the shared-encoder rows (\cnum{1}, \cnum{2}), one encoder runs at each frame on the union of the global and temporal candidate graphs, \cnum{2} adds the skeleton embedding to the actor node, and the same Temporal MP refines the temporal rows that both heads read. Row \cnum{7} removes the skeleton encoder, SkelHead and its loss, and the skeleton term of Eq.~\eqref{eq:node_injection}; the skeleton is then used only for keyframe selection, the actor cue of the dynamicity estimator, and the hidden-object policy.

\subsection{Random seeds and run variance}
All experiments use fixed seeds: 2021 for SGFN, MonoSSG, and In4Graph, 42 for MACL, and 123, the released default, for PSG4DFormer. Each result comes from a single training run because of the computational cost, so run-to-run variance is not reported; the bootstrap intervals (Sec.~\ref{sec:eval_details}) capture variation across test scans, not across training runs.

\subsection{Computing infrastructure}
The main experiments were run on a shared Ubuntu 22.04.5 LTS server (Linux kernel 6.8.0-71-generic) with NVIDIA H200 GPUs (141 GB each; driver 580.196.11) and two Intel Xeon Platinum 8462Y+ CPUs. Each training run used four GPUs, and 60 CPU cores and 900 GiB of system memory were allocated to our jobs. We used Python 3.10.14, PyTorch 2.4.1 with CUDA 12.1 and cuDNN 9.1.0, TorchVision 0.19.1, PyTorch Geometric 2.6.1, torch-scatter 2.1.2+pt24cu121, PyTorch Lightning 1.4.9, scikit-learn 1.7.2 for the dynamicity estimator, and the conda-forge builds of NumPy 2.2.6 and Open3D 0.18.0.

\end{document}